\pdfoutput=1
\documentclass[11pt,a4paper,onecolumn]{paper}
\usepackage{fix-cm}
\usepackage[all]{hypcap}
\usepackage[authoryear,round]{natbib}
\usepackage{float,placeins}
\usepackage{array,multirow}
\usepackage{tikz}
\usetikzlibrary{arrows.meta,positioning}

\definecolor{title_blue}{HTML}{204899}
\definecolor{cite_blue}{HTML}{044DC1}
\definecolor{cite_purple}{HTML}{7406A7}
\hypersetup{
  colorlinks=true,
  citecolor=cite_blue,
  linkcolor=cite_purple,
  urlcolor=cite_purple,
  pdftitle={AlphaCast: A Diffusion-Based Probabilistic Weather Forecasting System},
  pdfauthor={Gyeonghoon Ko, Yegon Kim, Jeongjun Lee, Giung Nam, Sunyoung Kim, Jeong Hoon Cho, Hyesook Lee, and Juho Lee}
}

\title{AlphaCast: A Diffusion-Based Probabilistic Weather Forecasting System}
\author[1]{Gyeonghoon Ko}
\author[1]{Yegon Kim}
\author[1]{Jeongjun Lee}
\author[1]{Giung Nam}
\author[2]{Sunyoung Kim}
\author[2]{Jeong Hoon Cho}
\author[2]{Hyesook~Lee}
\author[1,$\dagger$]{Juho Lee}
\affil[1]{KAIST}
\affil[2]{National Institute of Meteorological Sciences (NIMS)}
\correspondingauthor{$^\dagger$Principal Investigator (\email{juholee@kaist.ac.kr})}
\date{}

\begin{abstract}
We present AlphaCast, a diffusion-based probabilistic weather forecasting system developed from GenCast. AlphaCast-v0 implements the reference forecasting task in PyTorch with block-wise sparse attention, while AlphaCast-v1 increases processor capacity, expands the variable set, jointly predicts 6- and 12-h states, and changes fine-tuning loss weights. We pool complete forecast trajectories from separately trained models, combining stochastic variability within models with differences between their predictive distributions. We also adapt AlphaCast-v1 to operational GDAPS-KIM analyses and introduce a joint global--regional architecture that couples separate grid--mesh transfers through a shared processor, forecasting globally at \(0.25^\circ\) and over East Asia at \(0.125^\circ\). On 24 ERA5 initialization dates from the 2019 validation year, v1 achieves mean relative reductions of 3.0\% in ensemble-mean root-mean-square error and 3.7\% in continuous ranked probability score against v0, averaged over 83 shared non-precipitation channels and 30 common 12-h lead times. These gains accompany greater underdispersion at short lead times. Three-model v1 pools reduce underdispersion and improve day-5 scores for four representative variables in both 2019 and 2023 with 50 members in total. KIM adaptation reduces errors associated with dataset mismatch; day-5 scores remain higher than with ERA5 training and evaluation, possibly reflecting the shorter KIM fine-tuning record. The regional branch reduces wind and temperature errors in the tested fine-scale band relative to the same forecasts reconstructed from a \(0.25^\circ\) grid.
\end{abstract}

\begin{document}
\maketitle
\suppressfloats[t] %
\section{Introduction}\label{sec:introduction}
Probabilistic weather forecasts describe the range of plausible atmospheric evolutions as well as their expected state. Data-driven systems such as GraphCast and AIFS learn global medium-range forecasting from atmospheric analyses \citep{lam2023graphcast,lang2024aifs}. GenCast extends this approach to probabilistic prediction through conditional diffusion, generating ensembles of global weather trajectories by repeatedly sampling the next state conditioned on recent states \citep{price2025gencast}. This framework is a starting point for systems with different computational implementations, forecast variables, and regional requirements.

We present AlphaCast, a system developed from GenCast's diffusion and grid--mesh framework. AlphaCast-v0 is our independently trained PyTorch~\citep{paszke2019pytorch} implementation of the reference forecasting task; AlphaCast-v1 extends it with a broader task and revised architecture and training. We examine how forecast skill varies across combinations of these changes. Throughout the report, the GenCast baseline uses the original reference weights, while v0 and v1 denote our trained configurations.

A second development concerns the predictive distribution represented by an ensemble. Repeated diffusion sampling explores the distribution learned by one checkpoint, while different training runs can produce different approximations to that distribution. Motivated by deep ensembles and their connection to Bayesian model averaging \citep{lakshminarayanan2017deepensembles,wilson2020bayesian}, we combine complete trajectories from separately trained models or fine-tunes with different loss weights. Each trajectory uses one checkpoint throughout. Our principal comparisons hold the ensemble size at 50 members to examine whether diversity between models improves probabilistic forecasts beyond sampling from a single model.

We also develop AlphaCast for the operational analysis data and spatial resolution needed for regional forecasting. We fine-tune the ERA5-trained model on analyses from the Korea Meteorological Administration's Global Data Assimilation and Prediction System based on the Korean Integrated Model (GDAPS-KIM) \citep{shin2022kma}, accounting for differences in variable definitions and available fields. We further introduce a joint global--regional extension that forecasts the global atmosphere at \(0.25^\circ\) and East Asia at the provided \(0.125^\circ\) analysis resolution. Separate encoders and decoders connect the two grids to global and finer regional meshes; a shared Transformer supplies cross-scale context and is trained with denoising losses from both domains. This extension changes both the architecture and training procedure. We evaluate its regional forecasts against native-grid KIM analyses through day~15.

We organize the results around global forecast skill, model pooling and dispersion, adaptation to KIM analyses, and joint global--regional forecasting. The 2019 comparison shows that v1 improves aggregate forecast scores over v0 but exhibits greater underdispersion at short lead times. Three-model v1 pooling improves day-5 RMSE and CRPS for the four representative variables in both 2019 and 2023 and reduces short-range underdispersion, with more mixed effects at longer lead times. The ERA5-trained model has higher errors when initialized and verified with KIM, consistent with dataset mismatch. KIM adaptation narrows this gap, although its day-5 scores remain higher than those of the ERA5-trained model evaluated on ERA5, especially for Z500. We hypothesize that the much shorter KIM fine-tuning record contributes to this difference. The regional evaluation reports scores over the full native analysis domain.

This paper is organized as follows. Section~\ref{sec:gencast} describes the GenCast reference framework, Section~\ref{sec:alphacast} presents AlphaCast's development, and Section~\ref{sec:results} brings together the four evaluation questions. Section~\ref{sec:conclusion} summarizes the findings and remaining work.

\section{GenCast Reference Framework}\label{sec:gencast}\label{sec:overview}
GenCast is a diffusion-based model for probabilistic global weather forecasting. This section summarizes the GenCast reference framework inherited by AlphaCast \citep{price2025gencast}. Section~\ref{sec:alphacast} introduces our implementation and extensions; Appendix~\ref{app:reference-details} gives the detailed computations.

\subsection{Conditional Diffusion Forecasting}\label{sec:gencast-formulation}\label{sec:denoising-objective}
Let \(t\) be the latest input time in hours, \(\mathbf{X}_t\) the normalized weather state at time \(t\), and \(\mathbf{C}_t\) the static and time-dependent conditioning. GenCast predicts the next 12-h state from two states separated by 12~h:
\[
  p_\theta\bigl(\mathbf{Y}_{t+12}\mid\mathbf{X}_{t-12},\mathbf{X}_t,\mathbf{C}_t\bigr).
\]
The target \(\mathbf{Y}_{t+12}\) comprises changes in the input weather fields and target-only 12-h accumulated precipitation, giving 84 target channels from 83 input channels. Static fields, geographic features, and annual and local daily cycles provide conditioning. Appendix~\ref{app:variables} details the variables and normalization.

Training corrupts a clean target as \(\mathbf{Z}=\mathbf{Y}+\sigma\boldsymbol{\epsilon}\), where \(\boldsymbol{\epsilon}\) is spherical Gaussian noise and \(\sigma\) is sampled independently for each example. The denoiser is trained to predict \(\mathbf{Y}\) using a mean-squared-error loss weighted by noise level, grid-cell area, and forecast variable. At inference, iterative denoising generates a 12-h forecast. Autoregressive rollout advances the input window by 12~h to produce longer forecasts at 12-h intervals, while independent diffusion noise produces ensemble members from common initial conditions. Appendices~\ref{app:noise-objective} and~\ref{app:sampling} specify the noise law, loss normalization, and sampling schedule.

\subsection{Grid--Mesh Architecture and Two-Stage Training}\label{sec:architecture}\label{sec:gencast-training}
The denoiser combines the grid-to-mesh encoder and mesh-to-grid decoder design of GraphCast \citep{lam2023graphcast} with a noise-conditioned mesh Transformer \citep{price2025gencast}. The encoder transfers the noisy target and conditioning from the latitude--longitude grid to an icosahedral mesh refined five or six times, depending on the training stage. The processor updates the mesh embeddings, and the decoder combines them with the encoder's grid embeddings to reconstruct the output (Appendix Figure~\ref{fig:architecture-detail}). Appendix~\ref{app:reference-architecture} gives the mesh construction, transfer equations, and layer definitions.

GenCast first trains at \(1.0^\circ\) with a five-times-refined icosahedral mesh, then transfers the learned weights to \(0.25^\circ\) for fine-tuning with a six-times-refined mesh. Its official JAX~\citep{jax2018github} implementation\footnote{\url{https://github.com/google-deepmind/weathernext/tree/main/docs/weathernext1_gen}} uses 32 TPUv5 instances for approximately 3.5 days of pretraining and 1.5 days of fine-tuning \citep{price2025gencast}, totaling about \(3{,}840\) TPUv5-instance-hours across both stages. The grid-mesh formulation allows learned weights to transfer between resolutions.

\FloatBarrier
\section{The AlphaCast Forecasting System}\label{sec:alphacast}
In our evaluations, \emph{GenCast} denotes a port of the original reference weights; \emph{AlphaCast-v0} is our trained reference-size configuration, and \emph{AlphaCast-v1} combines the global-model development choices below. We use \emph{AlphaCast-Ens} for multi-model pools of v0 or v1 checkpoints, \emph{AlphaCast-KIM} for the global v1 model adapted to GDAPS-KIM analyses, and \emph{AlphaCast-KIM-Regional} for the joint global--regional extension of v1. Table~\ref{tab:model-lineage} compares GenCast, v0, and v1; Appendices~\ref{app:alphacast-details} and~\ref{app:adaptation-details} give implementation and training details.

The ERA5-based models and ensembles in Sections~\ref{sec:alphacast-implementation}--\ref{sec:model-ensemble-method} share the same training-data splits. The main models train on 1979--2018; 2019 serves as both validation and evaluation, without a separate test year. For operational use, we also train extended-data v0 and v1 checkpoints for both single-model forecasts and AlphaCast-Ens, using ERA5 through January 2026, excluding 2023 and the following two-week buffer. Appendix~\ref{app:era5-training} details the training and evaluation protocol.
\begin{table}[!htbp]
  \centering
  \caption{\textbf{Key differences between GenCast and AlphaCast.} Input times and forecast lead times are relative to the latest input; target channel counts are per lead time.}
  \label{tab:model-lineage}
  \small
  \setlength{\tabcolsep}{4pt}
  \renewcommand{\arraystretch}{1.12}
  \begin{tabular}{@{}>{\raggedright\arraybackslash}p{0.24\linewidth}*{3}{>{\raggedright\arraybackslash}p{0.23\linewidth}}@{}}
    \toprule
    Component & GenCast reference & AlphaCast-v0 & AlphaCast-v1 \\
    \midrule
    Input times \(\to\)\newline lead times (h) & \((-12,0)\to12\) & \((-12,0)\to12\) & \((-12,-6,0)\to(6,12)\) \\
    Processor size\newline (width / blocks / heads) & 512 / 16 / 4 & 512 / 16 / 4 & 768 / 24 / 6 \\
    Target channels /\newline added static fields & 84 / none & 84 / none & 87 / 3 orographic fields \\
    Attention & 32-hop pairs;\newline no QK normalization & Block-wise sparse;\newline QK RMS normalization & Block-wise sparse;\newline QK RMS normalization \\
    Fine-tuning weights & Base weights & Base weights & Synoptic weights \(\times3\) \\
    \bottomrule
  \end{tabular}
\end{table}

\subsection{AlphaCast-v0: PyTorch Reimplementation and Training}\label{sec:alphacast-implementation}\label{sec:alphacast-attention}\label{sec:pre-training}
AlphaCast-v0 is our trained PyTorch reimplementation of the reference-size GenCast model, using the same variable set, two-input 12-h prediction task, denoiser structure, and diffusion procedure. We implement block-wise sparse attention using PyTorch FlexAttention \citep{dong2025flexattention}, with parameter-free RMS normalization of each head's queries and keys. Mesh vertices are grouped into blocks of 64, and the reference 32-hop graph selects the query--key block pairs to evaluate. Blocks with no connections in this graph are skipped. AlphaCast-v1 uses the same implementation; Appendices~\ref{app:attention} and~\ref{app:features} specify its attention layout, tensor shapes, and preprocessing. We pretrain AlphaCast-v0 on WeatherBench~2 ERA5 \citep{rasp2024weatherbench2,hersbach2020era5} at \(1.0^\circ\) and fine-tune at \(0.25^\circ\) with the base variable weights.

\subsection{From AlphaCast-v0 to AlphaCast-v1}\label{sec:forecast-formulation}\label{sec:development-ablation}
Whereas v0 follows GenCast's two-input, 12-h task, AlphaCast-v1 conditions on three states spaced six hours apart and jointly predicts two future states:
\[
  p_\theta\bigl(\mathbf{Y}_{t+6},\mathbf{Y}_{t+12}
  \mid\mathbf{X}_{t-12},\mathbf{X}_{t-6},\mathbf{X}_t,\mathbf{C}_t\bigr).
\]
For input variables, predictions at both lead times represent changes from the latest input at \(t\). Each autoregressive call advances by 12~h. AlphaCast-v1 adds surface pressure, 2-m dew-point temperature, and total column water as inputs and targets following AIFS \citep{lang2024aifs}, together with three static orographic descriptors for conditioning. We increase the processor's number of blocks, hidden width, and number of attention heads by a factor of 1.5. Training follows the two-stage schedule in Section~\ref{sec:pre-training}, with fine-tuning loss weights tripled for selected synoptic variables. The two stages together use approximately \(5{,}400\) NVIDIA H200 GPU-hours per model (Table~\ref{tab:alphacast-training-compute}). Appendices~\ref{app:targets-rollout} and~\ref{sec:pre-training-variables} give model and training details.

Our development experiments compare joint 6- and 12-h prediction (\(\mathrm{J}\)), increased processor capacity (\(\mathrm{C}\)), expanded weather variables and static orographic inputs (\(\mathrm{V}\)), and synoptic fine-tuning loss weights (\(\mathrm{W}\)); AlphaCast-v1 combines all four. Section~\ref{sec:global-performance} reports the development comparisons in Table~\ref{tab:development-ablation}. Appendix~\ref{app:ablation-protocol} gives the protocol.

\subsection{AlphaCast-Ens: Model Ensembles}\label{sec:model-ensemble-method}
We use model ensembles to represent uncertainty in the conditional forecast distribution learned by diffusion. Previous studies have estimated epistemic uncertainty through disagreement among conditional diffusion models, including in ERA5 temperature forecasting \citep{chan2024hyperdm} and data-limited conditional image generation \citep{berry2024decu}. We adopt this interpretation for AlphaCast, using differences between trained models to represent epistemic uncertainty about the learned forecast distribution, alongside the variability generated by diffusion sampling within each model. Pooling these predictions aims to improve predictive calibration by incorporating both within-model and between-model variations.

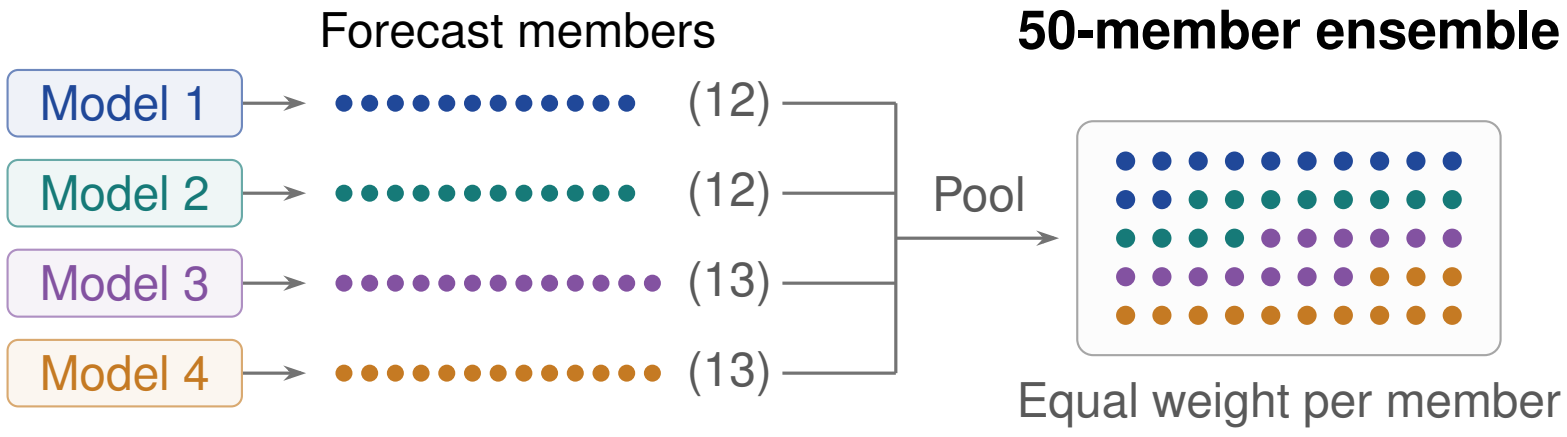
\begin{figure}[!htbp]
  \centering
  \begin{tikzpicture}[
    x=1cm,y=.85cm,font=\sffamily\footnotesize,
    model/.style={rounded corners=2pt,minimum width=1.55cm,
      minimum height=.42cm,inner sep=3pt},
    flow/.style={-{Stealth[length=1.5mm,width=1mm]},
      draw=black!55,line width=.6pt}
  ]
    \definecolor{ensembleone}{HTML}{204899}
    \definecolor{ensembletwo}{HTML}{167A78}
    \definecolor{ensemblethree}{HTML}{8352A1}
    \definecolor{ensemblefour}{HTML}{C57A23}
    \node at (2.60,1.62) {Forecast members};
    \node[font=\sffamily\small\bfseries] at (7.70,1.62)
      {50-member ensemble};

    \foreach \modelid/\rowpos/\membercount/\modelcolor in {
      1/1.05/12/ensembleone,
      2/.35/12/ensembletwo,
      3/-.35/13/ensemblethree,
      4/-1.05/13/ensemblefour} {
      \node[model,draw=\modelcolor!65,fill=\modelcolor!7,
        text=\modelcolor] (model\modelid) at (0,\rowpos)
        {Model \modelid};
      \draw[flow] (model\modelid.east) -- (1.20,\rowpos);
      \foreach \memberid in {1,...,\membercount} {
        \fill[\modelcolor]
          ({1.45+.17*(\memberid-1)},\rowpos) circle (1.6pt);
      }
      \node[text=black!65] at (4.00,\rowpos) {(\membercount)};
      \draw[draw=black!55,line width=.6pt]
        (4.35,\rowpos) -- (5.10,\rowpos);
    }
    \draw[draw=black!55,line width=.6pt] (5.10,-1.05) -- (5.10,1.05);
    \draw[flow] (5.10,0) -- (6.18,0);
    \node[above,text=black!65] at (5.65,.05) {Pool};

    \draw[rounded corners=3pt,draw=black!35,fill=black!1]
      (6.30,-.91) rectangle (9.10,.91);
    \foreach \memberid in {0,...,49} {
      \pgfmathtruncatemacro{\membercol}{mod(\memberid,10)}
      \pgfmathtruncatemacro{\memberrow}{floor(\memberid/10)}
      \ifnum\memberid<12
        \def\membercolor{ensembleone}
      \else\ifnum\memberid<24
        \def\membercolor{ensembletwo}
      \else\ifnum\memberid<37
        \def\membercolor{ensemblethree}
      \else
        \def\membercolor{ensemblefour}
      \fi\fi\fi
      \fill[\membercolor]
        ({6.62+.24*\membercol},{.60-.30*\memberrow}) circle (1.8pt);
    }
    \node[text=black!65] at (7.70,-1.30) {Equal weight per member};
  \end{tikzpicture}
  \caption{\textbf{AlphaCast-Ens: an illustrative four-model pool.} Each dot represents a
  complete forecast trajectory. Pooling 12, 12, 13, and 13 trajectories gives
  50 equally weighted members; each trajectory uses one model throughout.}
  \label{fig:model-ensemble}
\end{figure}

We combine models trained in separate runs. Each ensemble member is a complete forecast trajectory generated by one model, and we pool these trajectories with equal weight per member (Figure~\ref{fig:model-ensemble}). Our principal global comparisons hold the total ensemble size at 50 to assess the contribution of model diversity. Section~\ref{sec:multi-model-ensembles} evaluates the effects on forecast skill and dispersion.

\subsection{AlphaCast-KIM: Adaptation to GDAPS-KIM Analyses}\label{sec:kim-adaptation}
GDAPS-KIM is the Korea Meteorological Administration's Global Data Assimilation and Prediction System based on the Korean Integrated Model; it produces operational analyses using hybrid four-dimensional ensemble-variational data assimilation \citep{shin2022kma}. We develop \emph{AlphaCast-KIM} by fine-tuning ERA5-trained AlphaCast-v1 on these analyses, using six-hourly data from 2020--2025 interpolated from the provided \(0.125^\circ\) analysis grid to \(0.25^\circ\). Training excludes 2023 and the first two weeks of 2024, which serve as validation and evaluation data, but includes later dates.

We convert GDAPS-KIM analyses to the weather variables used by AlphaCast-v1. The precipitation targets and three orographic fields come from ERA5. Starting from the ERA5-trained AlphaCast-v1 weights, we fine-tune on KIM analyses with synoptic loss weights. Appendix~\ref{app:kim-details} details data preparation and training.

\subsection{AlphaCast-KIM-Regional: Joint Architecture and Fine-Tuning}\label{sec:regional-finetuning}
\input{figure/regional-architecture}
\emph{AlphaCast-KIM-Regional} extends AlphaCast-v1 with a regional branch that jointly forecasts the global atmosphere at \(0.25^\circ\) and East Asia at the provided KIM analysis resolution of \(0.125^\circ\). This extension introduces separate grid--mesh transfers for the two domains and trains them together through a shared processor. Regional atmospheric fields are cropped directly from the analysis grid over approximately \(9.69^\circ\)--\(60.19^\circ\)N and \(69.5^\circ\)--\(170.5^\circ\)E, with the same variables and temporal split as AlphaCast-KIM. Auxiliary ERA5 precipitation and orographic fields are directly interpolated onto the regional grid. Figure~\ref{fig:regional-architecture} shows how the two meshes support this joint forecast.

\begin{samepage}
Separate encoders and decoders connect the global grid to a six-times-refined icosahedral mesh and the regional grid to a crop of an eight-times-refined mesh. One Transformer processes both meshes. Directed edges supply global context to the regional branch. We initialize from ERA5-trained AlphaCast-v1 and fine-tune jointly on synchronized global and regional forecast windows. The denoising loss weights both domains and both lead times equally. Appendix~\ref{app:regional-details} gives the architecture and training details. Section~\ref{sec:evaluation-regional} reports forecast scores for the regional branch.
\par\end{samepage}

\section{Results}\label{sec:results}
We evaluate the systems introduced in Section~\ref{sec:alphacast} using ensemble-mean root mean squared error (RMSE) and continuous ranked probability score (CRPS). The ERA5 comparisons use cosine-latitude spatial weighting and average scores computed separately for each initialization. Unless stated otherwise, lead times are measured from the latest input, and the learned-model comparisons use 50 ensemble members.

\subsection{Global Forecast Performance}\label{sec:global-performance}
\paragraph{Reference and developed models on ERA5 (2019).}\label{sec:evaluation-2019}
We compare a PyTorch port of GenCast \citep{price2025gencast} using the original weights, AlphaCast-v0, and AlphaCast-v1 on 24 common starts. The ERA5 benchmarks use starts at 15-day intervals beginning 1 January. All models initialize from and verify against ERA5 at \(0.25^\circ\). We compare scores at common 12-h lead times. Tables~\ref{tab:results-rmse} and~\ref{tab:results-crps} report global, Northern Hemisphere (\(20^\circ\)--\(90^\circ\)N), and East Asia (\(20^\circ\)--\(55^\circ\)N, \(100^\circ\)--\(150^\circ\)E) scores at days~5, 10, and~15. AlphaCast-v1 has 3.0\% lower global RMSE and 3.7\% lower CRPS than v0, averaging relative differences equally across 83 non-precipitation channels and 30 common lead times. For Z500, Q850, U850, and T2m at days~5, 10, and~15, v1 has lower or equal RMSE and CRPS than GenCast and v0 globally and in the Northern Hemisphere; gains are less uniform in East Asia.
\begingroup
\newcommand{\forecastvariables}{Z500 & Q850 & U850 & T2m}
\newcommand{\forecastregion}[1]{%
  \rowcolor{title_blue!6}[0pt][0pt]\multicolumn{13}{@{}l@{}}{\strut\textbf{#1}} \\
}
\newcommand{\forecastscoretable}[1]{%
  \small
  \setlength{\tabcolsep}{2.5pt}%
  \renewcommand{\arraystretch}{1.12}%
  \begin{tabular*}{\linewidth}{@{\extracolsep{\fill}}>{\hspace{0.6em}}l*{4}{r}@{\hspace{0.8em}}*{4}{r}@{\hspace{0.8em}}*{4}{r}@{}}
    \toprule
    & \multicolumn{4}{c}{5 days} & \multicolumn{4}{c}{10 days} & \multicolumn{4}{c}{15 days} \\
    \cmidrule(lr){2-5}\cmidrule(lr){6-9}\cmidrule(lr){10-13}
    Model & \forecastvariables & \forecastvariables & \forecastvariables \\
    \midrule
    #1
    \bottomrule
  \end{tabular*}
}
\newcommand{\forecastscorenotes}{%
  \par\smallskip
  \parbox{\linewidth}{\footnotesize
    Z500: 500-hPa geopotential (\(\mathrm{m^2\,s^{-2}}\)); Q850: 850-hPa specific humidity (\(\mathrm{g\,kg^{-1}}\)); U850: 850-hPa zonal wind (\(\mathrm{m\,s^{-1}}\)); T2m: 2-m temperature (K).
    \textsuperscript{\(\dagger\)} ECMWF ensemble forecasts archived in TIGGE and verified against HRES analyses; other models verify against ERA5.
    Bold marks column minima within each region, including ties at displayed precision.}%
}

\begin{table}[!htbp]
  \centering
  \caption{\textbf{2019 ensemble forecast RMSE.} Root mean squared error of the ensemble mean at 5, 10, and 15 days.}
  \label{tab:results-rmse}
  \forecastscoretable{
    \forecastregion{A. Global}
    ECMWF\textsuperscript{\(\dagger\)} & 281.7 & 1.44 & 3.41 & 1.39 & 615.7 & 1.78 & 5.09 & \textbf{2.07} & 735.4 & 1.86 & 5.56 & \textbf{2.39} \\
    GenCast & 282.2 & 1.38 & 3.32 & 1.43 & 623.5 & 1.80 & 5.06 & 2.22 & 746.1 & 1.89 & 5.60 & 2.55 \\
    AlphaCast-v0 & 280.4 & 1.36 & 3.30 & 1.38 & 625.6 & 1.79 & 5.03 & 2.21 & 739.7 & 1.86 & 5.49 & 2.53 \\
    AlphaCast-v1 & \textbf{273.2} & \textbf{1.35} & \textbf{3.24} & \textbf{1.30} & \textbf{607.8} & \textbf{1.76} & \textbf{4.94} & 2.11 & \textbf{722.3} & \textbf{1.84} & \textbf{5.42} & 2.44 \\
    \forecastregion{B. Northern Hemisphere}
    ECMWF\textsuperscript{\(\dagger\)} & 312.6 & 1.27 & 3.63 & 1.80 & 681.7 & \textbf{1.66} & 5.52 & 2.72 & 835.2 & \textbf{1.78} & 5.93 & \textbf{3.25} \\
    GenCast & 307.3 & 1.23 & 3.51 & 1.77 & 689.0 & 1.69 & 5.45 & 2.85 & 837.9 & 1.81 & 5.88 & 3.42 \\
    AlphaCast-v0 & 302.8 & 1.22 & 3.45 & 1.71 & 690.6 & 1.67 & 5.41 & 2.85 & 831.0 & \textbf{1.78} & 5.81 & 3.37 \\
    AlphaCast-v1 & \textbf{291.9} & \textbf{1.20} & \textbf{3.35} & \textbf{1.61} & \textbf{671.0} & \textbf{1.66} & \textbf{5.37} & \textbf{2.70} & \textbf{815.5} & \textbf{1.78} & \textbf{5.79} & \textbf{3.25} \\
    \forecastregion{C. East Asia}
    ECMWF\textsuperscript{\(\dagger\)} & 236.1 & 1.41 & 3.36 & 1.61 & 473.4 & \textbf{1.64} & 4.97 & \textbf{2.33} & \textbf{532.2} & \textbf{1.88} & 5.09 & \textbf{2.69} \\
    GenCast & 217.7 & 1.34 & 3.04 & 1.68 & 470.1 & 1.76 & 4.97 & 2.57 & 540.2 & 1.93 & 5.01 & 2.90 \\
    AlphaCast-v0 & 208.1 & 1.34 & 2.93 & 1.56 & 478.2 & 1.71 & 4.96 & 2.48 & 534.6 & 1.90 & 4.96 & 2.84 \\
    AlphaCast-v1 & \textbf{201.9} & \textbf{1.32} & \textbf{2.92} & \textbf{1.49} & \textbf{466.7} & 1.71 & \textbf{4.88} & 2.49 & 552.3 & 1.92 & \textbf{4.89} & 2.83 \\
  }
  \forecastscorenotes
\end{table}

\begin{table}[!htbp]
  \centering
  \caption{\textbf{2019 ensemble forecast CRPS.} Continuous ranked probability score of the ensemble distribution at 5, 10, and 15 days.}
  \label{tab:results-crps}
  \forecastscoretable{
    \forecastregion{A. Global}
    ECMWF\textsuperscript{\(\dagger\)} & 118.0 & 0.69 & 1.69 & 0.61 & 264.0 & 0.88 & 2.58 & \textbf{0.89} & 316.2 & 0.94 & 2.84 & \textbf{1.02} \\
    GenCast & 119.4 & 0.65 & 1.61 & 0.62 & 267.5 & 0.89 & 2.55 & 0.95 & 323.2 & 0.95 & 2.85 & 1.10 \\
    AlphaCast-v0 & 119.4 & 0.64 & 1.59 & 0.59 & 267.4 & 0.88 & 2.52 & 0.93 & 317.7 & 0.93 & 2.78 & 1.07 \\
    AlphaCast-v1 & \textbf{112.9} & \textbf{0.63} & \textbf{1.57} & \textbf{0.56} & \textbf{256.8} & \textbf{0.86} & \textbf{2.46} & \textbf{0.89} & \textbf{307.5} & \textbf{0.92} & \textbf{2.74} & \textbf{1.02} \\
    \forecastregion{B. Northern Hemisphere}
    ECMWF\textsuperscript{\(\dagger\)} & 149.0 & 0.59 & 1.82 & 0.86 & 336.7 & \textbf{0.81} & 2.84 & 1.30 & 418.1 & 0.90 & 3.10 & 1.56 \\
    GenCast & 146.7 & 0.57 & 1.73 & 0.83 & 339.1 & 0.82 & 2.80 & 1.34 & 418.6 & 0.91 & 3.05 & 1.63 \\
    AlphaCast-v0 & 145.8 & 0.57 & 1.71 & 0.80 & 339.7 & 0.82 & 2.77 & 1.33 & 413.4 & \textbf{0.89} & 3.02 & 1.59 \\
    AlphaCast-v1 & \textbf{138.7} & \textbf{0.55} & \textbf{1.66} & \textbf{0.74} & \textbf{329.2} & \textbf{0.81} & \textbf{2.74} & \textbf{1.26} & \textbf{405.2} & \textbf{0.89} & \textbf{3.00} & \textbf{1.53} \\
    \forecastregion{C. East Asia}
    ECMWF\textsuperscript{\(\dagger\)} & 119.5 & 0.68 & 1.70 & 0.83 & 238.0 & \textbf{0.82} & 2.55 & \textbf{1.18} & 276.8 & \textbf{0.95} & 2.67 & \textbf{1.39} \\
    GenCast & 107.3 & 0.63 & 1.53 & 0.82 & \textbf{232.4} & 0.87 & 2.59 & 1.30 & \textbf{273.7} & 0.98 & 2.62 & 1.47 \\
    AlphaCast-v0 & 105.6 & 0.63 & 1.48 & 0.76 & 235.3 & 0.85 & 2.59 & 1.24 & 273.8 & 0.96 & 2.59 & 1.43 \\
    AlphaCast-v1 & \textbf{98.4} & \textbf{0.61} & \textbf{1.47} & \textbf{0.72} & 233.0 & 0.84 & \textbf{2.54} & 1.24 & 279.8 & 0.97 & \textbf{2.56} & 1.43 \\
  }
  \forecastscorenotes
\end{table}
\endgroup

\begin{figure}[!htbp]
  \centering
  \includegraphics[width=\linewidth]{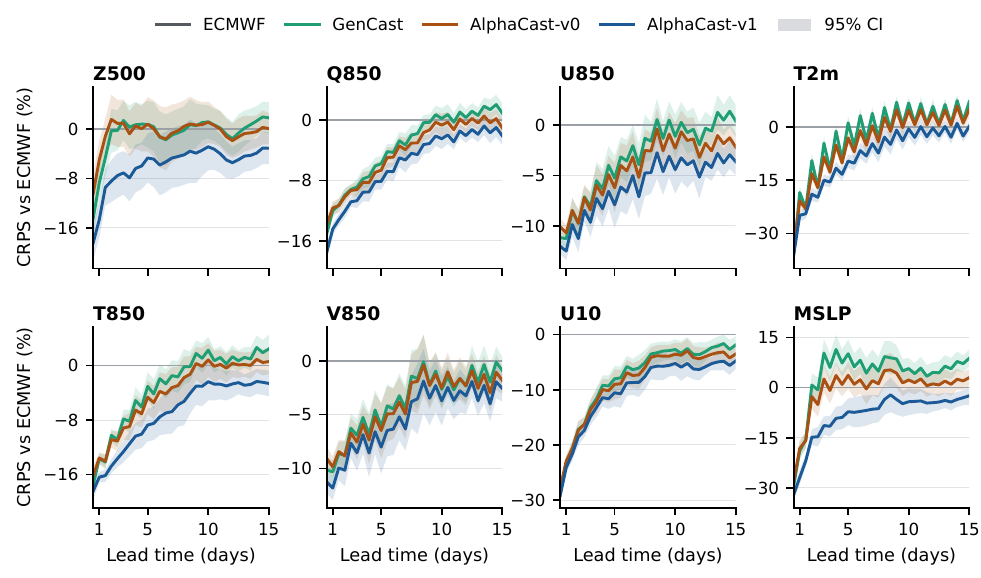}
  \caption{\textbf{Global 2019 CRPS relative to ECMWF, paired by start.} Lines show \(100(\mathrm{CRPS}_{\text{model}}/\mathrm{CRPS}_{\mathrm{ECMWF}}-1)\) over the 24 paired starts at common 12-h elapsed lead times; the gray line at zero is ECMWF, and lower is better. Shaded bands are 95\% confidence intervals of the paired per-start difference.}
  \label{fig:crps-curves-2019}
\end{figure}

\paragraph{Comparison with the ECMWF archive.}
We compare against ECMWF forecasts archived in TIGGE \citep{bougeault2010tigge} and verified against HRES analyses. Tables~\ref{tab:results-rmse} and~\ref{tab:results-crps} report scores for all 25 archived starts. The paired comparison uses 24 starts matched by calendar date (Figure~\ref{fig:crps-curves-2019}; Appendix~\ref{app:paired-ecmwf}). AlphaCast-v1 has lower CRPS than ECMWF at every lead time for seven of the eight plotted variables; its T2m CRPS is no more than 1\% higher after day~11. Across the 1350 combinations of 45 shared variables and 30 lead times, AlphaCast-v1 has lower CRPS in 98.4\%.

\paragraph{Development comparisons for AlphaCast-v1.}\label{sec:development-results}
Table~\ref{tab:development-ablation} compares the changes defined in Section~\ref{sec:development-ablation} using 50-member ensembles on the same 24 starts. Individual changes have mixed effects. Joint prediction with a larger processor (\(\mathrm{JC}\)) improves four of the six comparisons, and the full v1 configuration has the lowest CRPS in all six. Appendix~\ref{app:ablation-protocol} gives the comparison protocol.
\begin{table}[!htbp]
  \centering
  \caption{\textbf{Development of AlphaCast-v1.} Global CRPS change (\%) from AlphaCast-v0 on 24 starts in 2019; negative values indicate lower CRPS. Each row is one training run; bold marks column minima. \(\mathrm{J}\): joint 6- and 12-h prediction; \(\mathrm{C}\): increased processor capacity; \(\mathrm{V}\): added weather variables and static orographic inputs; \(\mathrm{W}\): synoptic loss weights.}
  \label{tab:development-ablation}
  \small
  \begin{tabular*}{\linewidth}{@{\extracolsep{\fill}}lrrrrrr@{}}
    \toprule
     & \multicolumn{4}{c}{5 days} & \multicolumn{2}{c}{Z500 at longer lead times} \\
    \cmidrule(lr){2-5}\cmidrule(lr){6-7}
    Configuration & Z500 & Q850 & U850 & T2m & 10 days & 15 days \\
    \midrule
    AlphaCast-v0 & 0.0 & 0.0 & 0.0 & 0.0 & 0.0 & 0.0 \\
    \(\mathrm{W}\) (weights) & \(-0.9\) & \(+0.2\) & \(-0.1\) & \(+0.3\) & \(-0.8\) & \(-0.1\) \\
    \(\mathrm{C}\) (capacity) & \(-2.2\) & \(-1.3\) & \(-0.9\) & \(+2.6\) & \(-1.9\) & \(+0.8\) \\
    \(\mathrm{V}\) (variables) & \(-1.6\) & \(-0.5\) & \(-0.2\) & \(+0.8\) & \(-1.7\) & \(+0.3\) \\
    \(\mathrm{JC}\) (joint \& capacity) & \(-4.4\) & \(+0.4\) & \(-1.0\) & \(-5.3\) & \(-2.2\) & \(+0.1\) \\
    \(\mathrm{JCVW}\) (AlphaCast-v1) & \(\mathbf{-5.4}\) & \(\mathbf{-1.6}\) & \(\mathbf{-1.8}\) & \(\mathbf{-6.7}\) & \(\mathbf{-3.9}\) & \(\mathbf{-3.2}\) \\
    \bottomrule
  \end{tabular*}
\end{table}

\begin{figure}[!htbp]
  \centering
  \includegraphics[width=\linewidth]{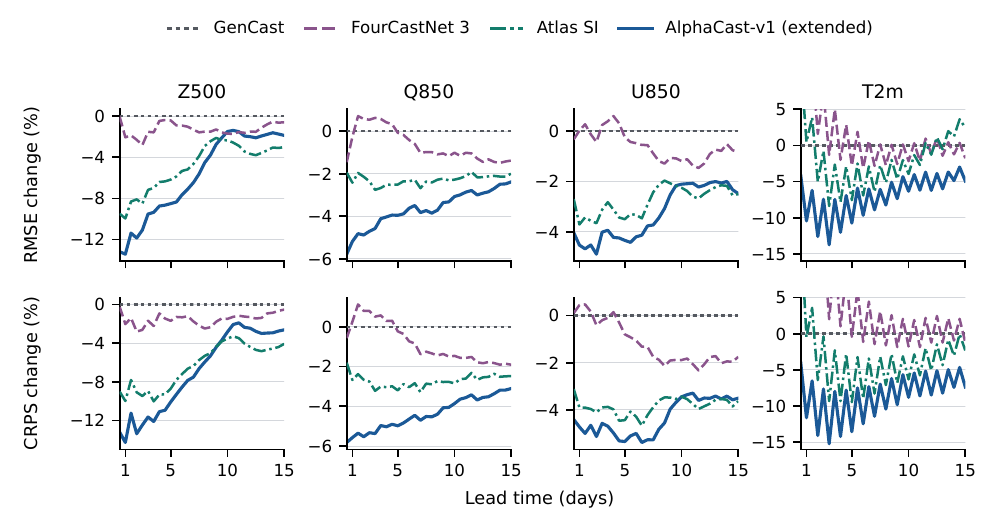}
  \par\smallskip
  {\small
  \renewcommand{\arraystretch}{1.04}%
  \begin{tabular*}{\linewidth}{@{\extracolsep{\fill}}l*{6}{r}@{}}
    \toprule
     & \multicolumn{4}{c}{5 days} & \multicolumn{2}{c}{Z500 at longer lead times} \\
    \cmidrule(lr){2-5}\cmidrule(lr){6-7}
    Model & Z500 & Q850 & U850 & T2m & 10 days & 15 days \\
    \midrule
    GenCast & 297.0/124.6 & 1.377/0.659 & 3.402/1.650 & 1.490/0.639 & 646.5/271.7 & 778.9/334.5 \\
    FourCastNet 3 & 295.7/122.4 & 1.376/0.657 & 3.394/1.637 & 1.448/0.636 & 635.5/267.6 & 774.3/332.7 \\
    Atlas SI & 278.6/113.7 & 1.342/0.638 & 3.283/1.577 & 1.377/0.578 & \textbf{631.3/262.1} & \textbf{755.5/320.9} \\
    AlphaCast-v1 (extended) & \textbf{271.7/112.0} & \textbf{1.322/0.626} & \textbf{3.255/1.562} & \textbf{1.330/0.552} & 636.8/263.9 & 764.3/325.7 \\
    \bottomrule
  \end{tabular*}\par}
  \caption{\textbf{Global 2023 ERA5 benchmark.} The curves show \(100(\mathrm{score}_{\mathrm{model}}/\mathrm{score}_{\mathrm{GenCast}}-1)\) for ensemble-mean RMSE (top) and CRPS (bottom) at common 12-h lead times. Negative values indicate lower scores. The table gives absolute RMSE/CRPS pairs in \(\mathrm{m^2\,s^{-2}}\) (Z500), \(\mathrm{g\,kg^{-1}}\) (Q850), \(\mathrm{m\,s^{-1}}\) (U850), and K (T2m). Bold marks the lowest displayed scores.}
  \label{fig:benchmark-2023}
\end{figure}

\paragraph{Extended-data benchmark on ERA5 (2023).}\label{sec:evaluation-2023}
AlphaCast-v1 (extended) denotes the operational variant fine-tuned on the longer ERA5 training record defined in Section~\ref{sec:alphacast} and Appendix~\ref{app:era5-training}. We compare it with GenCast, FourCastNet~3 \citep{bonev2025fourcastnet3}, and Atlas SI \citep{kossaifi2026atlas} on the same 24 calendar dates in 2023. All models use 50 members. AlphaCast-v1 (extended) has the lowest global RMSE and CRPS at day~5 for all four variables in Figure~\ref{fig:benchmark-2023}. At days~10 and~15, Atlas SI has the lowest Z500 RMSE and CRPS, while AlphaCast-v1 has the lowest RMSE and CRPS for T2m.

\subsection{Model Pooling and Ensemble Dispersion}\label{sec:multi-model-ensembles}

\begin{figure}[!htbp]
  \centering
  \includegraphics[width=\linewidth]{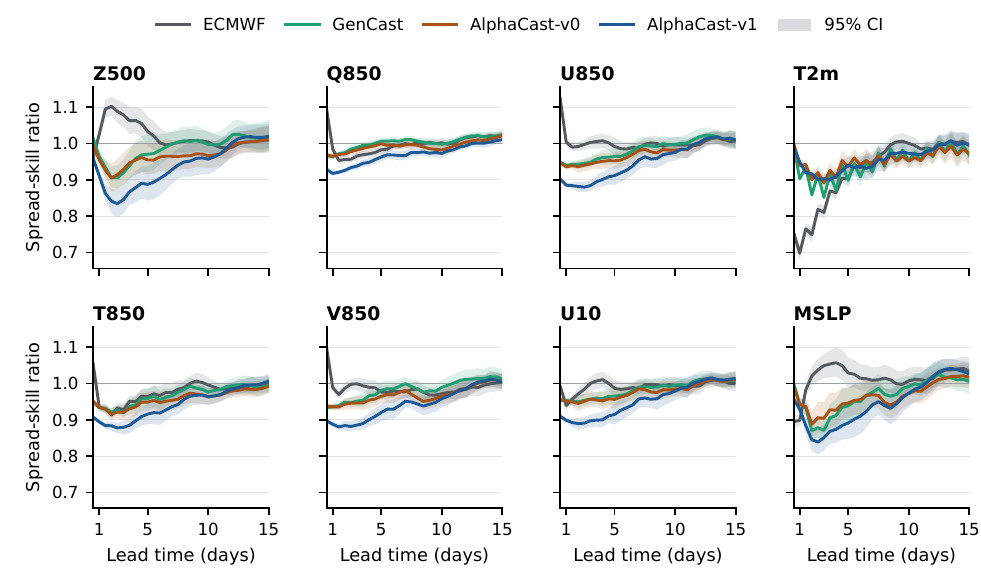}
  \caption{\textbf{Global 2019 spread--skill ratios.} SSR follows Equation~\eqref{eq:ssr}. Shaded bands show 95\% intervals over 24 paired starts. AlphaCast and GenCast verify against ERA5, and ECMWF verifies against HRES analyses.}
  \label{fig:ssr-curves-2019}
\end{figure}

\paragraph{Dispersion of individual models.}\label{sec:dispersion}
During the first week of the 2019 forecasts, AlphaCast-v1 has the lowest spread--skill ratio (SSR) among the three ERA5 models for all plotted variables except T2m (Figure~\ref{fig:ssr-curves-2019}). Z500 reaches its lowest SSR around days~2--3 and approaches one at longer lead times. Appendix~\ref{sec:appendix-ssr} reports the same diagnostic for all 45 shared variables.

\begin{table}[!htbp]
  \centering
  \caption{\textbf{Global scores for 50-member AlphaCast-v0 ensembles on ERA5.} The comparison uses 24 starts in 2019. The 4-model pool combines forecasts from four independently trained models. Units are \(\mathrm{m^2\,s^{-2}}\) for Z500, \(\mathrm{g\,kg^{-1}}\) for Q850, \(\mathrm{m\,s^{-1}}\) for U850, and K for T2m. RMSE and CRPS are averaged over starts; spread is the square root of ensemble variance averaged over grid points and starts. Bold marks lower RMSE/CRPS or higher spread in each pair.}
  \label{tab:pool-z500}
  {\small
  \setlength{\tabcolsep}{3pt}%
  \renewcommand{\arraystretch}{1.12}%
  \begin{tabular*}{\linewidth}{@{\extracolsep{\fill}}ll*{6}{r}@{}}
    \toprule
     & & \multicolumn{4}{c}{5 days} & \multicolumn{2}{c}{Z500 at longer lead times} \\
    \cmidrule(lr){3-6}\cmidrule(lr){7-8}
    Metric & Ensemble & Z500 & Q850 & U850 & T2m & 10 days & 15 days \\
    \midrule
    \multirow{2}{*}{RMSE} & Single model & 280.4 & 1.364 & 3.300 & \textbf{1.382} & 625.6 & 739.7 \\
     & 4-model pool & \textbf{269.8} & \textbf{1.346} & \textbf{3.237} & 1.385 & \textbf{614.1} & \textbf{737.3} \\
    \midrule
    \multirow{2}{*}{CRPS} & Single model & 119.4 & 0.645 & 1.594 & \textbf{0.595} & 267.4 & 317.7 \\
     & 4-model pool & \textbf{114.1} & \textbf{0.634} & \textbf{1.564} & 0.597 & \textbf{262.0} & \textbf{317.1} \\
    \midrule
    \multirow{2}{*}{Spread} & Single model & 266.8 & 1.351 & 3.119 & 1.284 & 602.0 & 746.7 \\
     & 4-model pool & \textbf{275.7} & \textbf{1.362} & \textbf{3.167} & \textbf{1.318} & \textbf{608.8} & \textbf{747.6} \\
    \bottomrule
  \end{tabular*}\par}
\end{table}

\begin{figure}[!htbp]
  \centering
  \includegraphics[width=\linewidth]{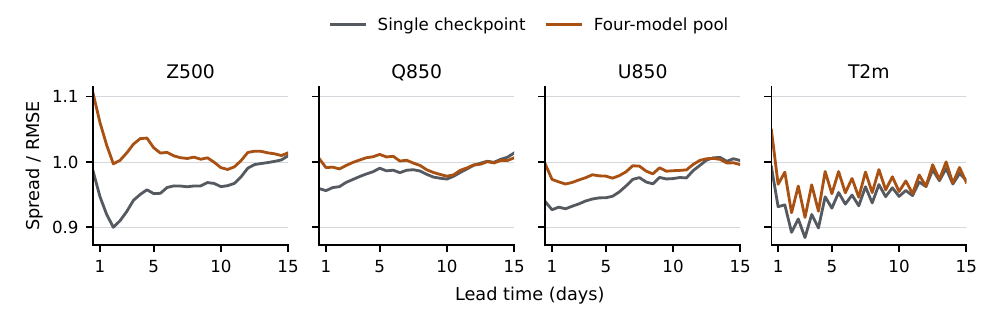}
  \caption{\textbf{Spread-to-RMSE ratios for 50-member AlphaCast-v0 ensembles on ERA5.} The ratio divides the square root of ensemble variance averaged over grid points and starts by the mean per-start RMSE.}
  \label{fig:pool-spread-v0}
\end{figure}

\paragraph{AlphaCast-v0 pooling.}\label{sec:multi-v0}
We compare a 50-member pool with a 50-member single-checkpoint ensemble on 24 ERA5 starts. We draw 12 or 13 members without replacement from each of four independently trained models' 50-member ensembles and weight all pooled members equally. Pooling lowers Z500 RMSE and CRPS at days~5, 10, and~15 (Table~\ref{tab:pool-z500}). At day~5, pooling improves Q850 and U850 and slightly worsens T2m. The day~5 global Z500 spread-to-RMSE ratio rises to just above one (Figure~\ref{fig:pool-spread-v0}).

\FloatBarrier
\paragraph{AlphaCast-v1 pooling.}\label{sec:multi-v1}
We compare a 50-member pool from three separately trained models with a 50-member single-model ensemble on 24 common starts in each of 2019 and 2023. The 2023 comparison uses the extended-data models.
\begin{table}[!htbp]
  \centering
  \caption{\textbf{Three-model AlphaCast-v1 pooling on ERA5 in 2019 and 2023.} The 2023 comparison uses AlphaCast-v1 (extended). Within each year, the single-model ensemble and three-model pool each have 50 members on the same 24 starts. Units are \(\mathrm{m^2\,s^{-2}}\) for Z500, \(\mathrm{g\,kg^{-1}}\) for Q850, \(\mathrm{m\,s^{-1}}\) for U850, and K for T2m. RMSE and CRPS are averaged over starts. Spread follows the definition in Table~\ref{tab:pool-z500}. Bold marks lower RMSE/CRPS or higher spread in each pair.}
  \label{tab:v1-ensemble}
  {\small
  \setlength{\tabcolsep}{3pt}\renewcommand{\arraystretch}{1.0}
  \begin{tabular*}{\linewidth}{@{\extracolsep{\fill}}ll*{6}{r}@{}}
    \toprule
     & & \multicolumn{4}{c}{5 days} & \multicolumn{2}{c}{Z500 at longer lead times} \\
    \cmidrule(lr){3-6}\cmidrule(lr){7-8}
    Metric & Ensemble & Z500 & Q850 & U850 & T2m & 10 days & 15 days \\
    \midrule
    \multicolumn{8}{l}{\textbf{2019}} \\
    \midrule
    \multirow{2}{*}{RMSE} & Single model & 273.2 & 1.346 & 3.243 & 1.301 & 607.8 & \textbf{722.3} \\
     & 3-model pool & \textbf{267.7} & \textbf{1.333} & \textbf{3.205} & \textbf{1.283} & \textbf{596.8} & 723.1 \\
    \midrule
    \multirow{2}{*}{CRPS} & Single model & 112.9 & 0.634 & 1.565 & 0.555 & 256.8 & \textbf{307.5} \\
     & 3-model pool & \textbf{110.0} & \textbf{0.627} & \textbf{1.540} & \textbf{0.546} & \textbf{252.0} & 308.3 \\
    \midrule
    \multirow{2}{*}{Spread} & Single model & 242.5 & 1.285 & 2.938 & 1.214 & 580.5 & \textbf{732.8} \\
     & 3-model pool & \textbf{252.5} & \textbf{1.311} & \textbf{3.004} & \textbf{1.242} & \textbf{590.5} & 732.5 \\
    \midrule
    \multicolumn{8}{l}{\textbf{2023 (extended)}} \\
    \midrule
    \multirow{2}{*}{RMSE} & Single model & 271.7 & 1.322 & 3.255 & 1.330 & 636.8 & 764.3 \\
     & 3-model pool & \textbf{264.8} & \textbf{1.310} & \textbf{3.213} & \textbf{1.312} & \textbf{633.9} & \textbf{758.7} \\
    \midrule
    \multirow{2}{*}{CRPS} & Single model & 112.0 & 0.626 & 1.562 & 0.552 & \textbf{263.9} & 325.7 \\
     & 3-model pool & \textbf{109.2} & \textbf{0.619} & \textbf{1.537} & \textbf{0.543} & 264.3 & \textbf{324.4} \\
    \midrule
    \multirow{2}{*}{Spread} & Single model & 235.8 & 1.251 & 2.909 & 1.191 & 600.7 & 750.6 \\
     & 3-model pool & \textbf{244.3} & \textbf{1.266} & \textbf{2.981} & \textbf{1.222} & \textbf{605.5} & \textbf{751.3} \\
    \bottomrule
  \end{tabular*}\par}
\end{table}

\FloatBarrier

\begin{figure}[!htbp]
  \centering
  \includegraphics[width=\linewidth]{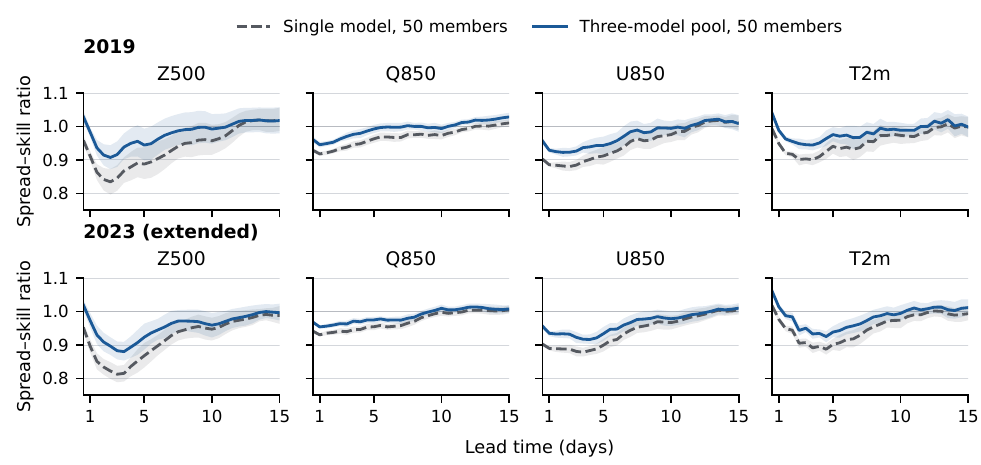}
  \caption{\textbf{Dispersion of the three-model AlphaCast-v1 ensemble in 2019 and 2023.} Rows show 2019 (top) and 2023 with AlphaCast-v1 (extended; bottom), at common 12-h lead times. Single-model and pooled ensembles both contain 50 members; the pool allocates 17, 17, and 16 members to the three models. SSR follows Equation~\eqref{eq:ssr}. Shaded bands show pointwise 95\% bootstrap intervals over the 24 common starts within each year.}
  \label{fig:v1-ensemble}
\end{figure}

Pooling lowers day-5 RMSE and CRPS for all four variables in both years, and all eight paired 95\% CRPS intervals exclude zero. At longer lead times, pooling slightly worsens both Z500 scores at day~15 in 2019 and CRPS at day~10 in 2023; the remaining displayed Z500 scores improve (Table~\ref{tab:v1-ensemble}). Pooling reduces short-range underdispersion in both years (Figure~\ref{fig:v1-ensemble}).

\paragraph{Selected heavy-rainfall cases with AlphaCast-v0.}\label{sec:multi-rain}
To compare pooling with drawing more samples from a single checkpoint, we evaluate 50- and 200-member single-checkpoint ensembles and a 200-member pool containing 50 members from each of the four v0 models. We initialize and verify against ERA5. The cases are 12-h rainfall totals ending at 06~UTC over \(20^\circ\)--\(50^\circ\)N, \(110^\circ\)--\(145^\circ\)E on 29 June, 27 August, 22 September (Tapah), and 2 October (Mitag) 2019. We forecast exceedance wherever at least half the members exceed the threshold. We sum unweighted counts across cases and compute the critical success index (CSI) as hits divided by the sum of hits, misses, and false alarms.

\begin{figure}[!htbp]
  \centering
  \includegraphics[width=\linewidth]{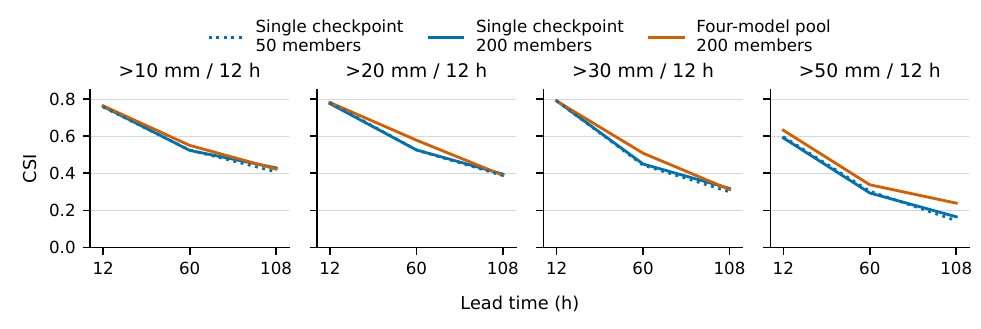}
  \caption{\textbf{AlphaCast-v0 CSI for four rainfall cases verified against ERA5 at 12, 60, and 108~h.} Single-checkpoint ensembles have 50 or 200 members; the pooled ensemble has 200 (50 from each of four independently trained models).}
  \label{fig:korea-csi}
\end{figure}

\begin{figure}[!htbp]
  \centering
  \includegraphics[width=\linewidth]{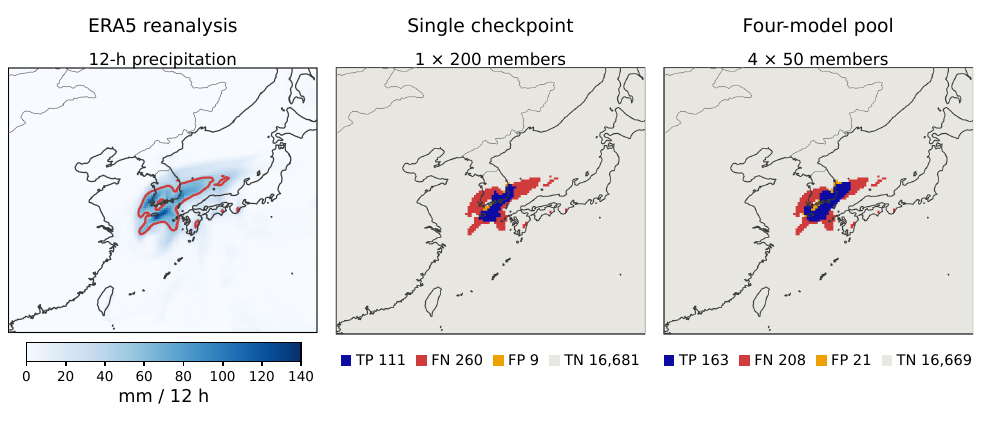}
  \caption{\textbf{Typhoon Tapah rainfall and AlphaCast-v0 forecast outcomes.} The red contour marks 50~mm in the ERA5 12-h total on 22 September 2019. The forecast lead time is 108~h. Counts are true positives (TP), false negatives (FN), false positives (FP), and true negatives (TN).}
  \label{fig:tapah-map}
\end{figure}

At 60~h, the 200-member pool has higher CSI than the 200-member single-checkpoint ensemble at all four thresholds (Figure~\ref{fig:korea-csi}). At 108~h, pooling leads only at 50~mm. Increasing the single-model ensemble from 50 to 200 members produces a smaller gain than pooling 200 members across models. For Tapah, pooling yields more hits and more false alarms (Figure~\ref{fig:tapah-map}).

\subsection{Adaptation to KIM Analyses}\label{sec:evaluation-kim}
\begin{figure}[!htbp]
  \centering
  \includegraphics[width=\linewidth]{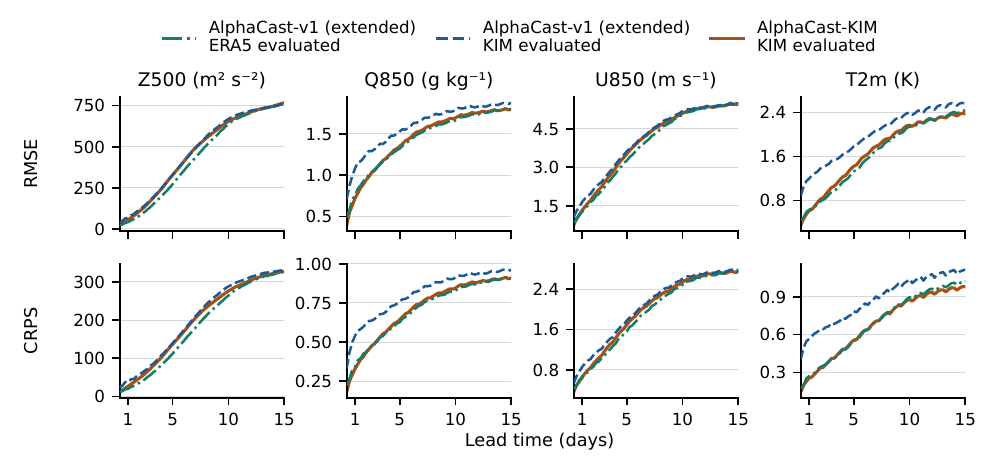}
  \caption{\textbf{Global scores with ERA5 and KIM analyses.} RMSE of the ensemble mean (top) and ensemble CRPS (bottom) at 6-h intervals, using 50 members on the same 24 dates in 2023. ``ERA5 evaluated'' and ``KIM evaluated'' indicate the analyses used for both initialization and verification. AlphaCast-v1 (extended) is trained on ERA5; AlphaCast-KIM is fine-tuned on KIM after ERA5 pretraining.}
  \label{fig:benchmark-kim}
\end{figure}

Figure~\ref{fig:benchmark-kim} compares three configurations on the same 24 dates in 2023, with 50 members and \(0.25^\circ\) analyses. AlphaCast-v1 (extended) is trained on ERA5 and initialized from and verified against either ERA5 or KIM; AlphaCast-KIM is fine-tuned on KIM after ERA5 pretraining and uses KIM for both initialization and verification. The ERA5-trained model generally has higher errors under KIM evaluation, particularly at short lead times. We hypothesize that this increase is due to a mismatch between the ERA5 and KIM datasets. Under common KIM evaluation, AlphaCast-KIM lowers day-5 RMSE and CRPS for Q850, U850, and T2m. Z500 effects vary by region (Table~\ref{tab:kim-regions}).

Compared with the ERA5-trained model evaluated on ERA5, AlphaCast-KIM has modestly higher day-5 scores for Q850, U850, and T2m: RMSE and CRPS differences range from 0.8\% to 8.4\%, whereas Z500 differences reach 21--22\%. These gaps narrow at longer lead times and sometimes reverse. We hypothesize that the shorter KIM fine-tuning record---roughly four years, compared with several decades of ERA5 training data---contributes to the remaining gap (Appendix~\ref{app:kim-details}).

\begin{table}[!htbp]
  \centering
  \caption{\textbf{Z500 scores against KIM analyses by region.} Both models share KIM initial conditions and verification. RMSE and CRPS are in \(\mathrm{m^2\,s^{-2}}\); bold marks the lower score in each pair. Regions follow Section~\ref{sec:evaluation-2019}.}
  \label{tab:kim-regions}
  {\small
  \setlength{\tabcolsep}{3pt}%
  \renewcommand{\arraystretch}{1.0}%
  \begin{tabular*}{\linewidth}{@{\extracolsep{\fill}}>{\hspace{0.6em}}l*{6}{r}@{}}
    \toprule
     & \multicolumn{2}{c}{5 days} & \multicolumn{2}{c}{10 days} & \multicolumn{2}{c}{15 days} \\
    \cmidrule(lr){2-3}\cmidrule(lr){4-5}\cmidrule(lr){6-7}
    Model & RMSE & CRPS & RMSE & CRPS & RMSE & CRPS \\
    \midrule
    \rowcolor{title_blue!6}[0pt][0pt]\multicolumn{7}{@{}l@{}}{\strut\textbf{A. Global}} \\
    AlphaCast-v1 (extended) & \textbf{328.0} & 139.9 & 669.0 & 287.7 & \textbf{761.4} & 331.8 \\
    AlphaCast-KIM & 328.7 & \textbf{136.6} & \textbf{654.4} & \textbf{276.1} & 767.1 & \textbf{326.9} \\
    \rowcolor{title_blue!6}[0pt][0pt]\multicolumn{7}{@{}l@{}}{\strut\textbf{B. Northern Hemisphere}} \\
    AlphaCast-v1 (extended) & 362.5 & 176.6 & 754.5 & 370.3 & \textbf{814.5} & \textbf{410.2} \\
    AlphaCast-KIM & \textbf{352.4} & \textbf{170.1} & \textbf{735.9} & \textbf{359.1} & 830.5 & 416.9 \\
    \rowcolor{title_blue!6}[0pt][0pt]\multicolumn{7}{@{}l@{}}{\strut\textbf{C. East Asia}} \\
    AlphaCast-v1 (extended) & 258.1 & 129.3 & 484.8 & 241.7 & \textbf{565.4} & \textbf{295.0} \\
    AlphaCast-KIM & \textbf{234.9} & \textbf{114.5} & \textbf{444.7} & \textbf{223.0} & 573.8 & 297.1 \\
    \bottomrule
  \end{tabular*}\par}
\end{table}

\subsection{Joint Global--Regional Forecasting}\label{sec:evaluation-regional}
\begin{figure}[!htbp]
  \centering
  \includegraphics[width=\linewidth]{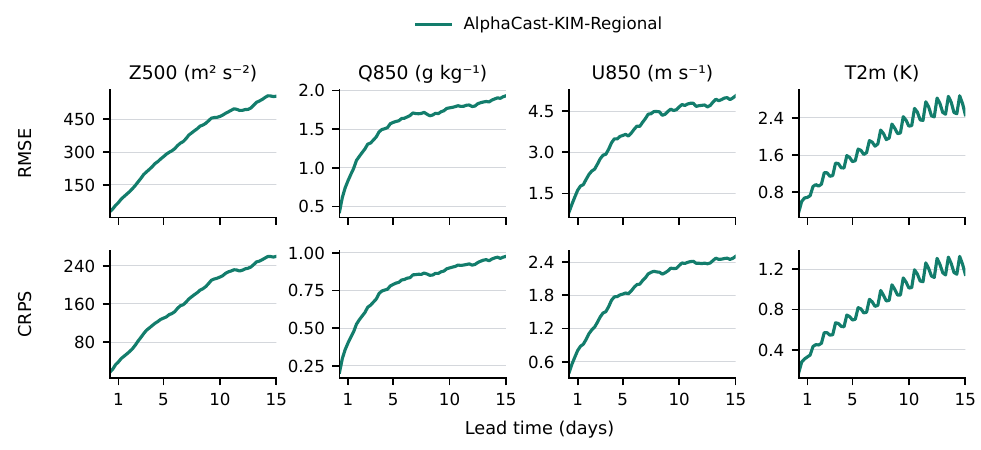}
  \caption{\textbf{Forecast skill of the regional branch.} AlphaCast-KIM-Regional RMSE of the ensemble mean (top) and ensemble CRPS (bottom) for Z500, Q850, U850, and T2m at 6-h intervals. Scores cover the full native \(0.125^\circ\) regional domain and use the same 24 KIM starts and 50-member ensembles as Table~\ref{tab:regional-results}.}
  \label{fig:regional-results}
\end{figure}

We evaluate the regional branch of AlphaCast-KIM-Regional on the same 24 dates in 2023, with 50 members per start and six-hourly forecasts through day~15. Initialization and verification use KIM analyses on the native \(0.125^\circ\) grid over the full regional domain, \(9.6875^\circ\)--\(60.1875^\circ\)N and \(69.5^\circ\)--\(170.5^\circ\)E. Scores use cosine-latitude weighting and are averaged over starts. These scores characterize the regional output on its native grid; the global-model East Asia scores above use a smaller domain and a \(0.25^\circ\) verification grid. Table~\ref{tab:regional-results} summarizes native-grid scores at days~5, 10, and~15, and Figure~\ref{fig:regional-results} shows how they change with lead time.
\begin{table}[!htbp]
  \centering
  \caption{\textbf{AlphaCast-KIM-Regional scores on the native regional grid.} RMSE of the ensemble mean and ensemble CRPS over the full \(0.125^\circ\) domain (\(9.6875^\circ\)--\(60.1875^\circ\)N, \(69.5^\circ\)--\(170.5^\circ\)E), averaged over 24 starts in 2023 with 50 members per start. Verification uses KIM analyses.}
  \label{tab:regional-results}
  {\small
  \setlength{\tabcolsep}{3pt}%
  \renewcommand{\arraystretch}{1.12}%
  \begin{tabular*}{\linewidth}{@{\extracolsep{\fill}}l*{6}{r}@{}}
    \toprule
     & \multicolumn{2}{c}{5 days} & \multicolumn{2}{c}{10 days} & \multicolumn{2}{c}{15 days} \\
    \cmidrule(lr){2-3}\cmidrule(lr){4-5}\cmidrule(lr){6-7}
    Variable & RMSE & CRPS & RMSE & CRPS & RMSE & CRPS \\
    \midrule
    Z500 (\(\mathrm{m^2\,s^{-2}}\)) & 278.5 & 130.2 & 461.8 & 216.2 & 554.1 & 259.6 \\
    Q850 (\(\mathrm{g\,kg^{-1}}\)) & 1.59 & 0.79 & 1.78 & 0.90 & 1.93 & 0.98 \\
    U850 (\(\mathrm{m\,s^{-1}}\)) & 3.61 & 1.82 & 4.65 & 2.34 & 5.05 & 2.50 \\
    T2m (\(\mathrm{K}\)) & 1.46 & 0.70 & 2.22 & 1.01 & 2.47 & 1.15 \\
    \bottomrule
  \end{tabular*}\par}
\end{table}

\paragraph{Information at the finer grid.}
We compare zonal spectra with native KIM analyses at days~1 and~5 over \(20^\circ\)--\(55^\circ\)N, \(100^\circ\)--\(150^\circ\)E (Appendix~\ref{app:regional-structure}). In the \(0.25^\circ\)--\(0.5^\circ\) wavelength band, U850 and T2m have positive band-skill point estimates relative to zero amplitude at both lead times. Both improve on the same forecasts reconstructed from a \(0.25^\circ\) grid, with paired 95\% intervals for error reduction above zero. Q850 has small positive band-skill estimates and improves on the reconstruction. Z500 has excess short-wavelength power and higher error than both controls. The band contains less than 0.1\% of nonzero-wavenumber zonal analysis power. These comparisons measure fine-scale error relative to the two controls.

\FloatBarrier
\section{Conclusion}\label{sec:conclusion}
AlphaCast builds on GenCast to provide probabilistic global and regional forecasts in PyTorch. Under the reported 2019 protocol, AlphaCast-v1 improves aggregate RMSE and CRPS over AlphaCast-v0, while exhibiting greater underdispersion at short lead times. The development comparisons show that individual changes do not consistently improve all forecast variables. Three-model v1 pools improve day-5 RMSE and CRPS for all four representative variables in both evaluation years at a fixed total of 50 members and reduce short-range underdispersion. The benefits become less uniform at longer lead times. Four-model v0 pools provide supporting results. The higher errors of ERA5-trained v1 under KIM initialization and verification are consistent with dataset mismatch. KIM adaptation narrows this gap, but day-5 scores remain higher than with ERA5 training and evaluation, particularly for Z500. The much smaller amount of KIM fine-tuning data may contribute to this remaining difference.

Adaptation to GDAPS-KIM analyses reduces errors associated with applying the ERA5-trained model to a different analysis system, although a gap remains relative to training and evaluating on ERA5. The joint global--regional architecture further extends AlphaCast to a $0.125^\circ$ East Asian grid through separate grid--mesh transfers and a shared processor. In the tested fine-scale band, U850 and T2m forecasts at days 1 and 5 have lower error than the same forecasts reconstructed from a $0.25^\circ$ grid.

Together, these developments provide a framework for studying how model design, ensemble construction, and adaptation to operational analyses affect probabilistic forecast skill. Further work should improve ensemble calibration across lead times, examine how the amount and diversity of operational analysis data affect adaptation, and expand evaluation to independent years and a wider range of severe weather events.

\section{Acknowledgements}
This research was supported by the ``Advanced GPU Utilization Support Program'' funded by the Government of the Republic of Korea (Ministry of Science and ICT). This work was supported by Institute of Information \& Communications Technology Planning \& Evaluation (IITP) grant funded by the Korea government (MSIT) (RS-2025-02653113, High-Performance Research AI Computing Infrastructure Support at the 2 PFLOPS Scale).

\bibliographystyle{plainnat}
\bibliography{references/references}

\begin{thebibliography}{21}
\providecommand{\natexlab}[1]{#1}
\providecommand{\url}[1]{\texttt{#1}}
\expandafter\ifx\csname urlstyle\endcsname\relax
  \providecommand{\doi}[1]{doi: #1}\else
  \providecommand{\doi}{doi: \begingroup \urlstyle{rm}\Url}\fi

\bibitem[Berry et~al.(2024)Berry, Brando, and Meger]{berry2024decu}
Lucas Berry, Axel Brando, and David Meger.
\newblock Shedding light on large generative networks: Estimating epistemic
  uncertainty in diffusion models.
\newblock In \emph{Proceedings of the Fortieth Conference on Uncertainty in
  Artificial Intelligence}, volume 244 of \emph{Proceedings of Machine Learning
  Research}, pages 360--376. PMLR, 2024.
\newblock URL \url{https://proceedings.mlr.press/v244/berry24a.html}.

\bibitem[Bonev et~al.(2025)Bonev, Kurth, Mahesh, Bisson, Kossaifi, Kashinath,
  Anandkumar, Collins, Pritchard, and Keller]{bonev2025fourcastnet3}
Boris Bonev, Thorsten Kurth, Ankur Mahesh, Mauro Bisson, Jean Kossaifi, Karthik
  Kashinath, Anima Anandkumar, William~D. Collins, Michael~S. Pritchard, and
  Alexander Keller.
\newblock {FourCastNet 3}: A geometric approach to probabilistic
  machine-learning weather forecasting at scale.
\newblock \emph{arXiv preprint arXiv:2507.12144}, 2025.
\newblock \doi{10.48550/arXiv.2507.12144}.

\bibitem[Bougeault et~al.(2010)Bougeault, Toth, Bishop, Brown,
  et~al.]{bougeault2010tigge}
Philippe Bougeault, Zoltan Toth, Craig Bishop, Barbara Brown, et~al.
\newblock The {THORPEX} interactive grand global ensemble.
\newblock \emph{Bulletin of the American Meteorological Society}, 91\penalty0
  (8):\penalty0 1059--1072, 2010.
\newblock \doi{10.1175/2010BAMS2853.1}.

\bibitem[Bradbury et~al.(2018)Bradbury, Frostig, Hawkins, Johnson, Katariya,
  Leary, Maclaurin, Necula, Paszke, Vander{P}las, Wanderman-{M}ilne, and
  Zhang]{jax2018github}
James Bradbury, Roy Frostig, Peter Hawkins, Matthew~James Johnson, Yash
  Katariya, Chris Leary, Dougal Maclaurin, George Necula, Adam Paszke, Jake
  Vander{P}las, Skye Wanderman-{M}ilne, and Qiao Zhang.
\newblock {JAX}: composable transformations of {P}ython+{N}um{P}y programs,
  2018.
\newblock URL \url{http://github.com/jax-ml/jax}.

\bibitem[Chan et~al.(2024)Chan, Molina, and Metzler]{chan2024hyperdm}
Matthew~A. Chan, Maria~J. Molina, and Christopher~A. Metzler.
\newblock Estimating epistemic and aleatoric uncertainty with a single model.
\newblock In \emph{Advances in Neural Information Processing Systems},
  volume~37, pages 109845--109870, 2024.
\newblock URL
  \url{https://proceedings.neurips.cc/paper_files/paper/2024/hash/c693c3ff83259aebcd55a41ab19a5d84-Abstract-Conference.html}.

\bibitem[Dong et~al.(2025)Dong, Feng, Guessous, Liang, and
  He]{dong2025flexattention}
Juechu Dong, Boyuan Feng, Driss Guessous, Yanbo Liang, and Horace He.
\newblock {Flex Attention}: A programming model for generating optimized
  attention kernels.
\newblock In \emph{Proceedings of Machine Learning and Systems}, volume~7.
  MLSys, 2025.
\newblock URL
  \url{https://proceedings.mlsys.org/paper_files/paper/2025/file/61a9278dfef5f871b5e472389f8d6fa1-Paper-Conference.pdf}.

\bibitem[{ECMWF}(2026)]{earthkitmeteo062}
{ECMWF}.
\newblock {earthkit-meteo}: Meteorological computations, version 0.6.2, 2026.
\newblock URL
  \url{https://github.com/ecmwf/earthkit-meteo/blob/0.6.2/src/earthkit/meteo/thermo/array/thermo.py}.
\newblock Thermodynamic conversion routines.

\bibitem[Hersbach et~al.(2020)Hersbach, Bell, Berrisford, Hirahara,
  Hor{\'a}nyi, Mu{\~n}oz-Sabater, Nicolas, Peubey, Radu, Schepers, Simmons,
  Soci, Abdalla, Abellan, Balsamo, Bechtold, Biavati, Bidlot, Bonavita,
  De~Chiara, Dahlgren, Dee, Diamantakis, Dragani, Flemming, Forbes, Fuentes,
  Geer, Haimberger, Healy, Hogan, H{\'o}lm, Janiskov{\'a}, Keeley, Laloyaux,
  Lopez, Lupu, Radnoti, de~Rosnay, Rozum, Vamborg, Villaume, and
  Th{\'e}paut]{hersbach2020era5}
Hans Hersbach, Bill Bell, Paul Berrisford, Shoji Hirahara, Andr{\'a}s
  Hor{\'a}nyi, Joaqu{\'i}n Mu{\~n}oz-Sabater, Julien Nicolas, Carole Peubey,
  Raluca Radu, Dinand Schepers, Adrian Simmons, Cornel Soci, Saleh Abdalla,
  Xavier Abellan, Gianpaolo Balsamo, Peter Bechtold, Gionata Biavati, Jean
  Bidlot, Massimo Bonavita, Giovanna De~Chiara, Per Dahlgren, Dick Dee, Michail
  Diamantakis, Rossana Dragani, Johannes Flemming, Richard Forbes, Manuel
  Fuentes, Alan Geer, Leo Haimberger, Sean Healy, Robin~J. Hogan, El{\'i}as
  H{\'o}lm, Marta Janiskov{\'a}, Sarah Keeley, Patrick Laloyaux, Philippe
  Lopez, Cristina Lupu, Gabor Radnoti, Patricia de~Rosnay, Iryna Rozum, Freja
  Vamborg, Sebastien Villaume, and Jean-No{\"e}l Th{\'e}paut.
\newblock The {ERA5} global reanalysis.
\newblock \emph{Quarterly Journal of the Royal Meteorological Society},
  146\penalty0 (730):\penalty0 1999--2049, 2020.
\newblock \doi{10.1002/qj.3803}.

\bibitem[Karras et~al.(2022)Karras, Aittala, Aila, and Laine]{karras2022edm}
Tero Karras, Miika Aittala, Timo Aila, and Samuli Laine.
\newblock Elucidating the design space of diffusion-based generative models.
\newblock In \emph{Advances in Neural Information Processing Systems},
  volume~35, pages 26565--26577, 2022.
\newblock \doi{10.52202/068431-1926}.

\bibitem[Kossaifi et~al.(2026)Kossaifi, Kovachki, Mardani, Leibovici, Ravuri,
  Shokar, Calvello, Abbas, Harrington, Subramaniam, Brenowitz, Bonev, Byeon,
  Kreis, Durran, Vahdat, Pritchard, and Kautz]{kossaifi2026atlas}
Jean Kossaifi, Nikola Kovachki, Morteza Mardani, Daniel Leibovici, Suman
  Ravuri, Ira Shokar, Edoardo Calvello, Mohammad~Shoaib Abbas, Peter
  Harrington, Ashay Subramaniam, Noah Brenowitz, Boris Bonev, Wonmin Byeon,
  Karsten Kreis, Dale Durran, Arash Vahdat, Mike Pritchard, and Jan Kautz.
\newblock Demystifying data-driven probabilistic medium-range weather
  forecasting, 2026.
\newblock URL \url{https://arxiv.org/abs/2601.18111v1}.

\bibitem[Lakshminarayanan et~al.(2017)Lakshminarayanan, Pritzel, and
  Blundell]{lakshminarayanan2017deepensembles}
Balaji Lakshminarayanan, Alexander Pritzel, and Charles Blundell.
\newblock Simple and scalable predictive uncertainty estimation using deep
  ensembles.
\newblock In \emph{Advances in Neural Information Processing Systems},
  volume~30. Curran Associates, Inc., 2017.
\newblock URL
  \url{https://proceedings.neurips.cc/paper_files/paper/2017/file/9ef2ed4b7fd2c810847ffa5fa85bce38-Paper.pdf}.

\bibitem[Lam et~al.(2023)Lam, Sanchez-Gonzalez, Willson, Wirnsberger,
  Fortunato, Alet, Ravuri, Ewalds, Eaton-Rosen, Hu, Merose, Hoyer, Holland,
  Vinyals, Stott, Pritzel, Mohamed, and Battaglia]{lam2023graphcast}
Remi Lam, Alvaro Sanchez-Gonzalez, Matthew Willson, Peter Wirnsberger, Meire
  Fortunato, Ferran Alet, Suman Ravuri, Timo Ewalds, Zach Eaton-Rosen, Weihua
  Hu, Alexander Merose, Stephan Hoyer, George Holland, Oriol Vinyals, Jacklynn
  Stott, Alexander Pritzel, Shakir Mohamed, and Peter Battaglia.
\newblock Learning skillful medium-range global weather forecasting.
\newblock \emph{Science}, 382\penalty0 (6677):\penalty0 1416--1421, 2023.
\newblock \doi{10.1126/science.adi2336}.

\bibitem[Lang et~al.(2024)Lang, Alexe, Chantry, Dramsch, Pinault, Raoult,
  Clare, Lessig, Maier-Gerber, Magnusson, Ben~Bouall{\`e}gue, Prieto~Nemesio,
  Dueben, Brown, Pappenberger, and Rabier]{lang2024aifs}
Simon Lang, Mihai Alexe, Matthew Chantry, Jesper Dramsch, Florian Pinault,
  Baudouin Raoult, Mariana C.~A. Clare, Christian Lessig, Michael Maier-Gerber,
  Linus Magnusson, Zied Ben~Bouall{\`e}gue, Ana Prieto~Nemesio, Peter~D.
  Dueben, Andrew Brown, Florian Pappenberger, and Florence Rabier.
\newblock {AIFS}---{ECMWF}'s data-driven forecasting system, 2024.
\newblock URL \url{https://arxiv.org/abs/2406.01465}.

\bibitem[Liu and Sherman(1976)]{liu1976reverse}
Wai-Hung Liu and Andrew~H. Sherman.
\newblock Comparative analysis of the {Cuthill--McKee} and the reverse
  {Cuthill--McKee} ordering algorithms for sparse matrices.
\newblock \emph{SIAM Journal on Numerical Analysis}, 13\penalty0 (2):\penalty0
  198--213, 1976.
\newblock \doi{10.1137/0713020}.

\bibitem[Lu et~al.(2025)Lu, Zhou, Bao, Chen, Li, and Zhu]{lu2025dpmsolverpp}
Cheng Lu, Yuhao Zhou, Fan Bao, Jianfei Chen, Chongxuan Li, and Jun Zhu.
\newblock {DPM-Solver++}: Fast solver for guided sampling of diffusion
  probabilistic models.
\newblock \emph{Machine Intelligence Research}, 22\penalty0 (4):\penalty0
  730--751, 2025.
\newblock \doi{10.1007/s11633-025-1562-4}.

\bibitem[Morton(1966)]{morton1966sequencing}
G.~M. Morton.
\newblock A computer oriented geodetic data base and a new technique in file
  sequencing.
\newblock Technical report, IBM Ltd., Ottawa, Canada, 1966.

\bibitem[Paszke et~al.(2019)Paszke, Gross, Massa, Lerer, Bradbury, Chanan,
  Killeen, Lin, Gimelshein, Antiga, Desmaison, K\"{o}pf, Yang, DeVito, Raison,
  Tejani, Chilamkurthy, Steiner, Fang, Bai, and Chintala]{paszke2019pytorch}
A.~Paszke, S.~Gross, F.~Massa, A.~Lerer, J.~Bradbury, G.~Chanan, T.~Killeen,
  Z.~Lin, N.~Gimelshein, L.~Antiga, A.~Desmaison, A.~K\"{o}pf, E.~Yang,
  Z.~DeVito, M.~Raison, A.~Tejani, S.~Chilamkurthy, B.~Steiner, L.~Fang,
  J.~Bai, and S.~Chintala.
\newblock {PyTorch}: an imperative style, high-performance deep learning
  library.
\newblock In \emph{Advances in Neural Information Processing Systems 32
  (NeurIPS 2019)}, 2019.

\bibitem[Price et~al.(2025)Price, Sanchez-Gonzalez, Alet, Andersson, El-Kadi,
  Masters, Ewalds, Stott, Mohamed, Battaglia, Lam, and
  Willson]{price2025gencast}
Ilan Price, Alvaro Sanchez-Gonzalez, Ferran Alet, Tom~R. Andersson, Andrew
  El-Kadi, Dominic Masters, Timo Ewalds, Jacklynn Stott, Shakir Mohamed, Peter
  Battaglia, Remi Lam, and Matthew Willson.
\newblock Probabilistic weather forecasting with machine learning.
\newblock \emph{Nature}, 637\penalty0 (8044):\penalty0 84--90, 2025.
\newblock \doi{10.1038/s41586-024-08252-9}.

\bibitem[Rasp et~al.(2024)Rasp, Hoyer, Merose, Langmore, Battaglia, Russell,
  Sanchez-Gonzalez, Yang, Carver, Agrawal, Chantry, Ben~Bouallegue, Dueben,
  Bromberg, Sisk, Barrington, Bell, and Sha]{rasp2024weatherbench2}
Stephan Rasp, Stephan Hoyer, Alexander Merose, Ian Langmore, Peter Battaglia,
  Tyler Russell, Alvaro Sanchez-Gonzalez, Vivian Yang, Rob Carver, Shreya
  Agrawal, Matthew Chantry, Zied Ben~Bouallegue, Peter Dueben, Carla Bromberg,
  Jared Sisk, Luke Barrington, Aaron Bell, and Fei Sha.
\newblock {WeatherBench 2}: A benchmark for the next generation of data-driven
  global weather models.
\newblock \emph{Journal of Advances in Modeling Earth Systems}, 16\penalty0
  (6):\penalty0 e2023MS004019, 2024.
\newblock \doi{10.1029/2023MS004019}.

\bibitem[Shin et~al.(2022)Shin, Ha, Ahn, Lee, Kim, Lee, and
  Clayton]{shin2022kma}
Hyun-Cheol Shin, Ji-Hyun Ha, Kwang~Deuk Ahn, Eun~Hee Lee, Chang~Hwan Kim,
  Yong~Hee Lee, and Adam Clayton.
\newblock An overview of {KMA}'s operational {NWP} data assimilation systems.
\newblock In Seon~Ki Park and Liang Xu, editors, \emph{Data Assimilation for
  Atmospheric, Oceanic and Hydrologic Applications (Vol. IV)}, pages 665--687.
  Springer, Cham, 2022.
\newblock \doi{10.1007/978-3-030-77722-7_26}.
\newblock URL
  \url{https://link.springer.com/chapter/10.1007/978-3-030-77722-7_26}.

\bibitem[Wilson and Izmailov(2020)]{wilson2020bayesian}
Andrew~G. Wilson and Pavel Izmailov.
\newblock Bayesian deep learning and a probabilistic perspective of
  generalization.
\newblock In \emph{Advances in Neural Information Processing Systems},
  volume~33, pages 4697--4708. Curran Associates, Inc., 2020.
\newblock URL
  \url{https://proceedings.neurips.cc/paper_files/paper/2020/file/322f62469c5e3c7dc3e58f5a4d1ea399-Paper.pdf}.

\end{thebibliography}

\clearpage
\appendix
\section{Additional Evaluation Details}\label{sec:appendix-2019}
This appendix expands the 2019 comparisons in Sections~\ref{sec:evaluation-2019} and~\ref{sec:multi-model-ensembles}, including paired ECMWF statistics and additional dispersion diagnostics.

\subsection{Paired comparison with ECMWF}\label{app:paired-ecmwf}
We pair 24 starts by calendar date and compare global scores at common 12-h elapsed lead times. We measure lead time from the latest ERA5 input at 18~UTC for the learned models and from initialization at 00~UTC for ECMWF. The learned models verify against ERA5 and ECMWF against HRES analyses. For each variable and lead time, we use a two-sided paired \(t\)-test at the 5\% level and report a 95\% confidence interval for the mean paired difference relative to the ECMWF mean. The tests are pointwise and unadjusted for multiple comparisons.

\begin{figure}[!htbp]
  \centering
  \includegraphics[width=\linewidth]{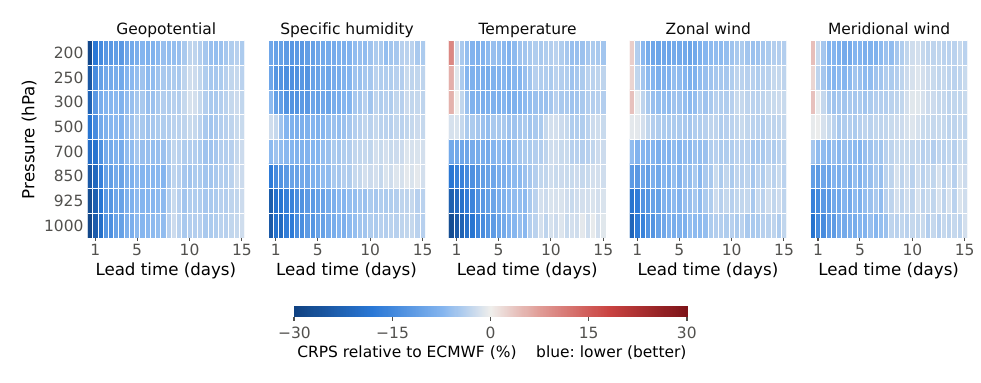}
  \caption{\textbf{Global 2019 pressure-level CRPS relative to ECMWF.} The five panels show \(100(\mathrm{CRPS}_{\text{AlphaCast-v1}}/\mathrm{CRPS}_{\mathrm{ECMWF}}-1)\) at eight common pressure levels and 12-h elapsed lead times. Blue denotes lower AlphaCast-v1 scores. Scores average all starts (24 for AlphaCast-v1 and 25 for ECMWF), with ERA5 and HRES verification, respectively.}
  \label{fig:pressure-2019}
\end{figure}

Across the 45 shared variables and 30 lead times, AlphaCast-v1 has significantly lower CRPS than ECMWF in 91.2\% of cells and significantly higher CRPS in 0.9\%; the latter occur mainly at 50~hPa and at 200--300~hPa within the first day. Figure~\ref{fig:pressure-2019} shows the pressure-level CRPS comparison using all available starts. AlphaCast-v0 and GenCast have lower CRPS in 77.9\% and 64.1\% of cells, respectively, with significantly lower scores in 50.0\% and 39.1\% and significantly higher scores in 5.0\% and 18.0\%. GenCast's significantly higher CRPS is concentrated in geopotential at 850--1000~hPa, MSLP after day~3, and temperature at 200--300~hPa.
For ensemble-mean RMSE (Figures~\ref{fig:scorecard-rmse-2019} and~\ref{fig:rmse-curves-2019}), the fractions of cells with lower, significantly lower, and significantly higher scores are 96.4\%, 74.1\%, and 1.1\% for AlphaCast-v1, 76.7\%, 37.6\%, and 4.7\% for AlphaCast-v0, and 63.1\%, 30.1\%, and 11.1\% for GenCast. Z50 is the only variable for which all three models have significantly higher RMSE than ECMWF at several lead times (11, 18, and 16 of the 30 lead times, respectively).

\subsection{Scorecards}\label{sec:appendix-scorecards}
\begin{figure}[!htbp]
  \centering
  \includegraphics[width=\linewidth]{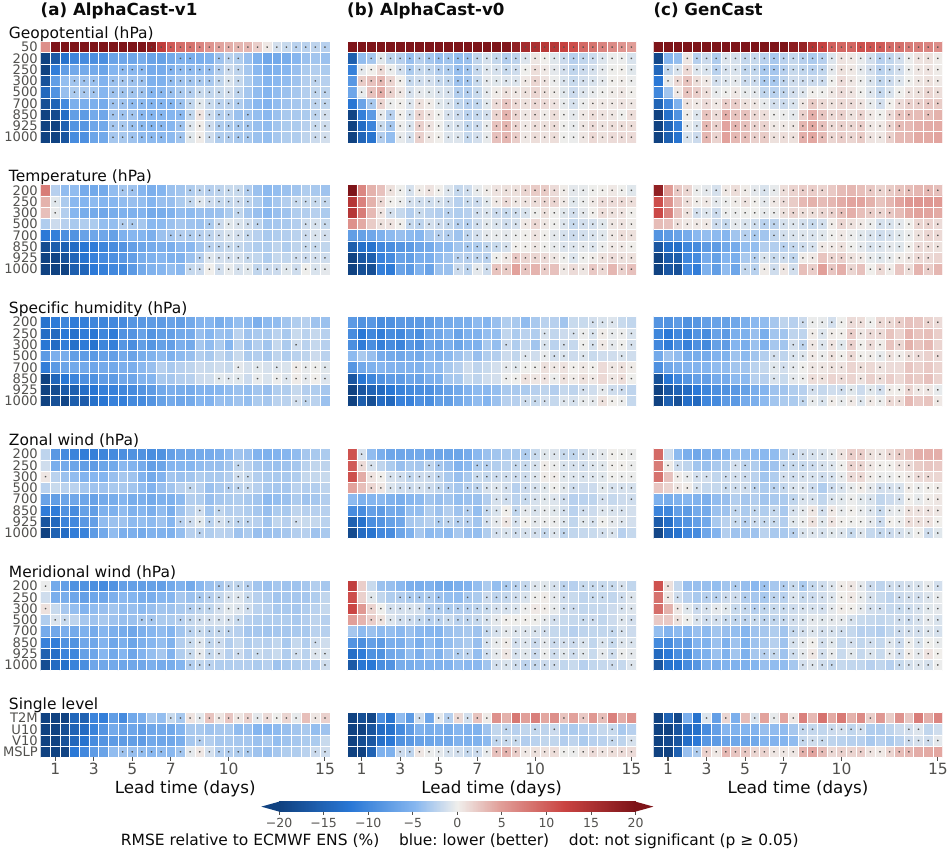}
  \caption{\textbf{Global 2019 RMSE scorecard relative to ECMWF.} Each cell shows \(100(\mathrm{RMSE}_{\text{model}}/\mathrm{RMSE}_{\mathrm{ECMWF}}-1)\) for the ensemble-mean forecasts over the 24 paired starts for one variable, pressure level, and 12-h elapsed lead time, clipped at \(\pm 20\%\); blue is lower. Dots mark cells whose paired difference is not significant (two-sided paired \(t\)-test, \(p \ge 0.05\), no multiplicity correction). The 45 variables are those in the ECMWF archive, excluding precipitation.}
  \label{fig:scorecard-rmse-2019}
\end{figure}

\begin{figure}[!htbp]
  \centering
  \includegraphics[width=\linewidth]{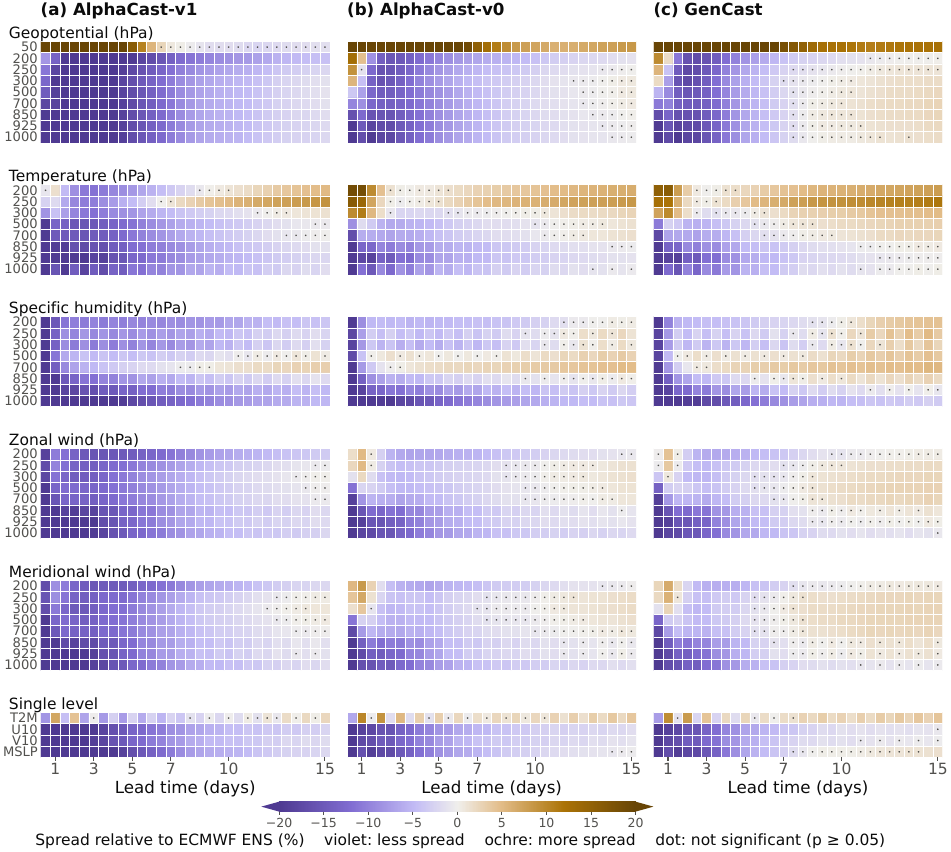}
  \caption{\textbf{Global 2019 spread scorecard relative to ECMWF.} As in Figure~\ref{fig:scorecard-rmse-2019}, for ensemble spread (the square root of the start-averaged ensemble variance). Violet marks smaller spread and ochre larger spread than ECMWF.}
  \label{fig:scorecard-spread-2019}
\end{figure}

Figures~\ref{fig:scorecard-rmse-2019} and~\ref{fig:scorecard-spread-2019} cover the 45 variables shared with the ECMWF archive, excluding precipitation.

\subsection{Lead-time curves}\label{sec:appendix-curves}
\begin{figure}[!htbp]
  \centering
  \includegraphics[width=\linewidth]{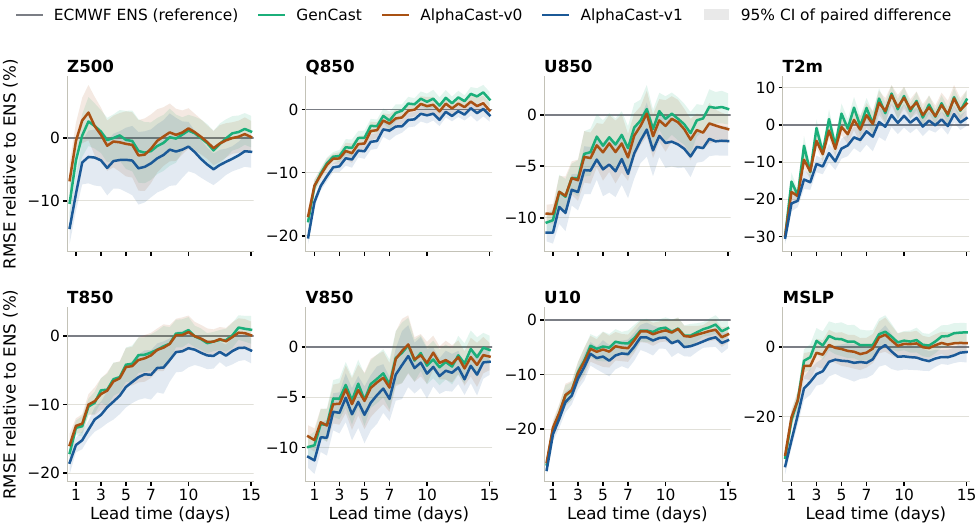}
  \caption{\textbf{Global 2019 RMSE relative to ECMWF, paired by start.} As in Figure~\ref{fig:crps-curves-2019}, for RMSE of the ensemble mean.}
  \label{fig:rmse-curves-2019}
\end{figure}

\begin{figure}[!htbp]
  \centering
  \includegraphics[width=\linewidth]{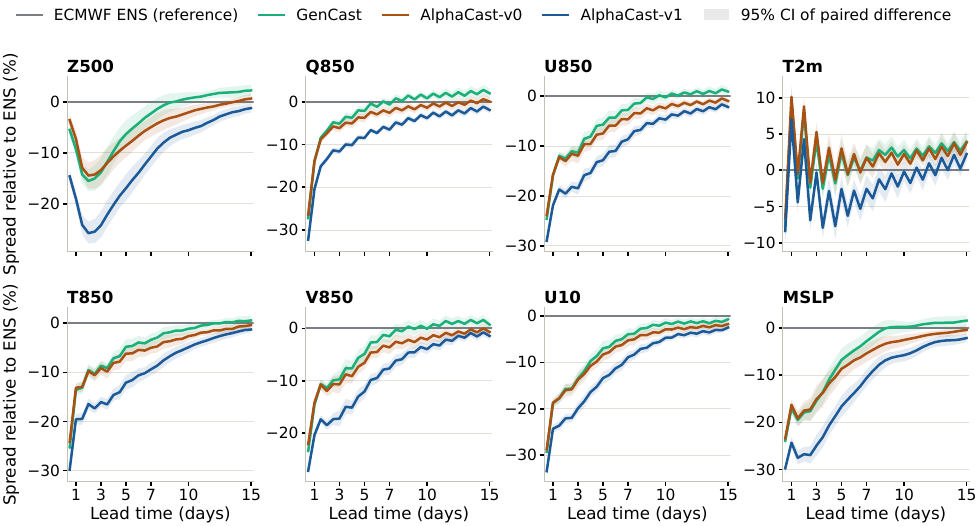}
  \caption{\textbf{Global 2019 spread relative to ECMWF, paired by start.} As in Figure~\ref{fig:crps-curves-2019}, for ensemble spread. Lines compare the square roots of start-averaged ensemble variances; bands use paired differences of per-start spread. Negative values mean smaller spread than ECMWF.}
  \label{fig:spread-curves-2019}
\end{figure}

Figures~\ref{fig:rmse-curves-2019} and~\ref{fig:spread-curves-2019} repeat Figure~\ref{fig:crps-curves-2019} for RMSE of the ensemble mean and for spread.

\subsection{Spread--skill ratio across variables}\label{sec:appendix-ssr}
We compute the spread--skill ratio as
\begin{equation}
  \mathrm{SSR} = \sqrt{\frac{M+1}{M}}\,
  \frac{\sqrt{\frac{1}{S}\sum_{s=1}^{S} \sigma_s^2}}{\sqrt{\frac{1}{S}\sum_{s=1}^{S} \mathrm{MSE}_s}},
  \label{eq:ssr}
\end{equation}
where \(\sigma_s^2\) is the latitude-weighted unbiased ensemble variance and \(\mathrm{MSE}_s\) is the latitude-weighted squared error of the ensemble mean for start \(s\). The prefactor corrects for finite ensemble size, following \citet{price2025gencast}. We use \(S=24\) starts and set \(M=50\) in the plotted correction for all curves, including the ECMWF reference. Values below one indicate underdispersion. The shaded bands show 95\% percentile bootstrap intervals over starts. For pooling, the trained models and member allocation are fixed.

\begin{figure}[!htbp]
  \centering
  \includegraphics[width=\linewidth]{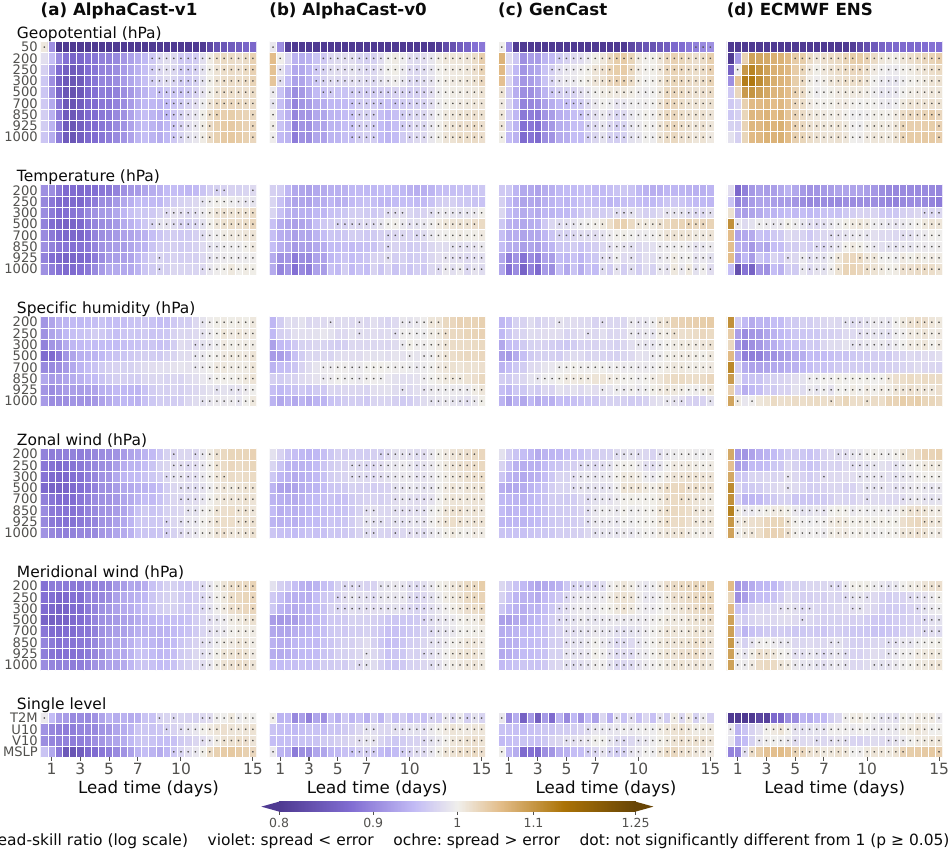}
  \caption{\textbf{Global 2019 spread--skill ratio scorecard.} Ratios follow Equation~\eqref{eq:ssr} for the 45 variables shared by the four ensembles, on a logarithmic scale centered at 1 and clipped to 0.8--1.25. Violet marks under-dispersion and ochre over-dispersion. Dots mark cells where the 95\% bootstrap interval over starts contains 1.}
  \label{fig:ssr-scorecard-2019}
\end{figure}

Figure~\ref{fig:ssr-scorecard-2019} extends Figure~\ref{fig:ssr-curves-2019} to all 45 shared variables. SSR is significantly below 1 in 67.4\%, 53.8\%, 43.9\%, and 40.7\% of variable--lead-time cells for AlphaCast-v1, AlphaCast-v0, GenCast, and ECMWF, respectively; their median ratios are 0.952, 0.973, 0.983, and 0.988. During the first three days, the three ERA5 models have similar T2m ratios, all above ECMWF's. All four ensembles show strong Z50 underdispersion around days~2.5--4.

\FloatBarrier
\section{GenCast Reference Details}\label{app:reference-details}

\subsection{Weather Variables and Conditioning}\label{app:variables}
\paragraph{Default weather variables.} GenCast and AlphaCast-v0 predict 83 input weather channels and 12-h accumulated precipitation, for 84 targets per lead time. Table~\ref{tab:weather-variables} also identifies the additions in AlphaCast-v1.
\begin{table}[t]
  \centering
  \caption{\textbf{Reference variables and AlphaCast extensions.} AlphaCast-v0 uses the default GenCast variable selection. The AlphaCast-v1 column identifies its additional weather and conditioning fields. A dash indicates that the variable is not used. The GDAPS-KIM adaptation additionally predicts 6-h precipitation (Section~\ref{sec:kim-adaptation}).}
  \label{tab:weather-variables}
  \small
  \begin{tabular*}{\linewidth}{@{\extracolsep{\fill}}llcc@{}}
    \toprule
    & & \multicolumn{2}{c}{Role} \\
    \cmidrule(lr){3-4}
    Type & Variable & AlphaCast-v0 & AlphaCast-v1 \\
    \midrule
    Pressure level & Geopotential & Input/Predicted & Input/Predicted \\
    & Specific humidity & Input/Predicted & Input/Predicted \\
    & Temperature & Input/Predicted & Input/Predicted \\
    & Zonal wind & Input/Predicted & Input/Predicted \\
    & Meridional wind & Input/Predicted & Input/Predicted \\
    & Vertical velocity in pressure coordinates & Input/Predicted & Input/Predicted \\
    \addlinespace
    Single level & 2-m temperature & Input/Predicted & Input/Predicted \\
    & 10-m zonal wind & Input/Predicted & Input/Predicted \\
    & 10-m meridional wind & Input/Predicted & Input/Predicted \\
    & Mean sea-level pressure & Input/Predicted & Input/Predicted \\
    & Sea-surface temperature & Input/Predicted & Input/Predicted \\
    & Surface pressure & --- & Input/Predicted \\
    & 2-m dew-point temperature & --- & Input/Predicted \\
    & Total column water & --- & Input/Predicted \\
    & 12-h accumulated precipitation & Predicted & Predicted \\
    \midrule
    Static field & Surface geopotential & Input & Input \\
    & Land--sea mask & Input & Input \\
    & Standard deviation of orography & --- & Input \\
    & Filtered standard deviation of subgrid orography & --- & Input \\
    & Slope of subgrid orography & --- & Input \\
    \addlinespace
    Grid geometry & Latitude & Input & Input \\
    & Longitude & Input & Input \\
    \addlinespace
    Time forcing & Local time of day & Input & Input \\
    & Annual cycle phase & Input & Input \\
    \bottomrule
  \end{tabular*}
  \par\smallskip
  \parbox{\linewidth}{\footnotesize Pressure levels (hPa): 50, 100, 150, 200, 250, 300, 400, 500, 600, 700, 850, 925, and 1000. Grid coordinates and time forcings are encoded as features rather than used as raw values.}
\end{table}

\paragraph{Conditioning and normalization.} The shared framework includes surface geopotential, the land--sea mask, geographic node and edge features, and periodic encodings of the annual and local daily cycles. Weather inputs are standardized by channel. For variables present in the inputs, the forecast target is the change from the latest physical state divided by its residual standard deviation. Precipitation is a target-only accumulation scaled by its own standard deviation. The implementation details are in Appendix~\ref{app:features}.

\subsection{Forecast Sampling}\label{app:sampling} A forecast call keeps \(\mathbf{X}\) and \(\mathbf{C}\) fixed and applies the clean-target denoiser \(D_\theta\) from Section~\ref{sec:architecture}. Initialize the candidate with spherical Gaussian noise scaled by 80. Following the GenCast sampling recipe \citep{price2025gencast}, use 20 positive noise levels from 80 to 0.03, uniformly spaced in \(\sigma^{1/7}\), followed by zero. For stochastic churn \citep{karras2022edm}, set \(\gamma=2.5/20\) inside the scheduled range \(\sigma\in[0.75,80]\), and \(\gamma=0\) outside it. The post-churn candidate \(\mathbf{Z}\) is the current candidate plus fresh spherical noise scaled by \(1.05\sqrt{s^2-\sigma^2}\), where \(s=(1+\gamma)\sigma\) is the noise level used for the first denoiser evaluation.

For the next scheduled level \(b>0\), set \(m=\sqrt{sb}\). DPM-Solver++(2S) \citep{lu2025dpmsolverpp} first constructs a midpoint candidate and then updates from the same post-churn candidate using the denoised midpoint:
\[
\begin{aligned}
  \mathbf{Z}_m &= (m/s)\mathbf{Z} + (1-m/s)D_\theta(\mathbf{Z},s;\mathbf{X},\mathbf{C}),\\
  \mathbf{Z}_{\mathrm{next}} &= (b/s)\mathbf{Z} + (1-b/s)D_\theta(\mathbf{Z}_m,m;\mathbf{X},\mathbf{C}).
\end{aligned}
\]
When \(b=0\), return \(D_\theta(\mathbf{Z},s;\mathbf{X},\mathbf{C})\) directly as the normalized sample \(\mathbf{Y}\).

\subsection{Grid--Mesh Denoising Architecture}\label{app:reference-architecture}
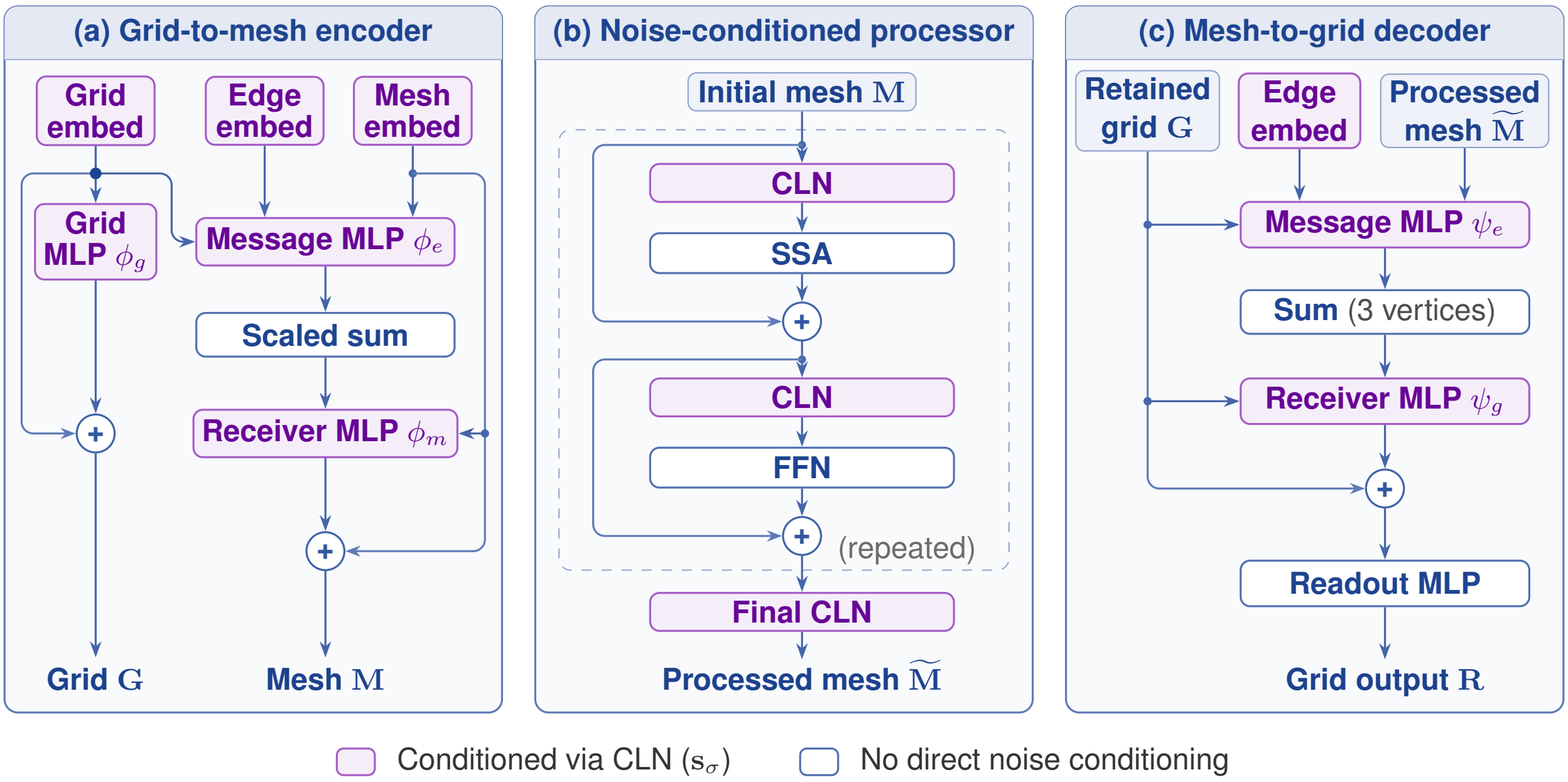
\begin{figure}[t]
  \centering
  \begin{tikzpicture}[
    x=1cm, y=1cm,
    font=\sffamily,
    >=Stealth,
    subarrow/.style={-{Stealth[length=1.7mm, width=1.22mm]}, draw=title_blue!84, semithick, rounded corners=3.5pt},
    resarrow/.style={-{Stealth[length=1.6mm, width=1.18mm]}, draw=title_blue!72, semithick, rounded corners=3.5pt},
    condbox/.style={fill=cite_purple!7, draw=cite_purple!65, semithick, rounded corners=2.8pt, align=center, inner xsep=2.5pt, inner ysep=2.2pt},
    plainbox/.style={fill=white, draw=title_blue!78, semithick, rounded corners=2.8pt, align=center, inner xsep=3pt, inner ysep=2.2pt},
    tagbox/.style={fill=title_blue!7, draw=title_blue!50, thin, rounded corners=2.5pt, align=center, inner xsep=2.5pt, inner ysep=2pt},
    outlbl/.style={anchor=base, font=\sffamily\footnotesize\bfseries, text=title_blue!92!black, text height=1.7ex, text depth=0.45ex, inner sep=1pt},
    addnode/.style={circle, draw=title_blue!85, fill=white, semithick, inner sep=0pt, minimum size=4.0mm, font=\sffamily\footnotesize\bfseries, text=title_blue!92}
  ]

    \draw[fill=title_blue!2.5, draw=title_blue!72, semithick, rounded corners=4pt]
      (0.00, 0.88) rectangle (5.24, 8.32);
    \begin{scope}
      \clip[rounded corners=4pt] (0.00, 0.88) rectangle (5.24, 8.32);
      \fill[title_blue!12] (0.00, 7.76) rectangle (5.24, 8.32);
      \draw[title_blue!40, thin] (0.00, 7.76) -- (5.24, 7.76);
    \end{scope}
    \node[font=\sffamily\footnotesize\bfseries, text=title_blue!95!black]
      at (2.62, 8.04) {(a) Grid-to-mesh encoder};

    \node[condbox, minimum width=1.24cm, minimum height=0.60cm, font=\sffamily\footnotesize\bfseries, text=cite_purple!90!black]
      (a_gemb) at (0.96, 7.22) {Grid\\[-1.5pt]embed};
    \node[condbox, minimum width=1.24cm, minimum height=0.60cm, font=\sffamily\footnotesize\bfseries, text=cite_purple!90!black]
      (a_eemb) at (2.74, 7.22) {Edge\\[-1.5pt]embed};
    \node[condbox, minimum width=1.24cm, minimum height=0.60cm, font=\sffamily\footnotesize\bfseries, text=cite_purple!90!black]
      (a_memb) at (4.30, 7.22) {Mesh\\[-1.5pt]embed};

    \node[condbox, minimum width=1.18cm, minimum height=0.62cm, font=\sffamily\footnotesize\bfseries, text=cite_purple!90!black]
      (a_gmlp) at (0.96, 5.84) {Grid\\[-1.5pt]MLP \(\phi_g\)};
    \node[condbox, minimum width=2.72cm, minimum height=0.50cm, font=\sffamily\footnotesize\bfseries, text=cite_purple!90!black]
      (a_msg) at (3.38, 5.84) {Message MLP \(\phi_e\)};

    \node[plainbox, minimum width=2.72cm, minimum height=0.46cm, font=\sffamily\footnotesize\bfseries, text=title_blue!95!black]
      (a_sum) at (3.38, 4.86) {Scaled sum};

    \node[addnode] (a_gadd) at (0.96, 3.82) {+};
    \node[condbox, minimum width=2.72cm, minimum height=0.50cm, font=\sffamily\footnotesize\bfseries, text=cite_purple!90!black]
      (a_rec) at (3.38, 3.82) {Receiver MLP \(\phi_m\)};

    \node[addnode] (a_madd) at (3.38, 2.58) {+};

    \node[outlbl] (a_out_grid) at (0.96, 1.12) {Grid \(\mathbf{G}\)};
    \node[outlbl] (a_out_mesh) at (3.38, 1.12) {Mesh \(\mathbf{M}\)};

    \draw[subarrow] (a_gemb.south) -- (a_gmlp.north);
    \draw[resarrow] (0.96, 6.56) -- (0.18, 6.56) -- (0.18, 3.82) -- (a_gadd.west);
    \draw[subarrow] (0.96, 6.56) -- (1.76, 6.56) -- (1.76, 5.84) -- (a_msg.west);
    \fill[title_blue!95!black] (0.96, 6.56) circle (1.75pt);

    \draw[subarrow] (a_eemb.south) -- (a_eemb.south |- a_msg.north);
    \draw[subarrow] (a_memb.south) -- (a_memb.south |- a_msg.north);
    \fill[title_blue!82] (4.30, 6.56) circle (1.25pt);
    \draw[resarrow] (4.30, 6.56) -- (5.06, 6.56) -- (5.06, 2.58) -- (a_madd.east);
    \fill[title_blue!82] (5.06, 3.82) circle (1.25pt);
    \draw[subarrow] (5.06, 3.82) -- (a_rec.east);

    \draw[subarrow] (a_gmlp.south) -- (a_gadd.north);
    \draw[subarrow] (a_gadd.south) -- (0.96, 1.46);
    \draw[subarrow] (a_msg.south) -- (a_sum.north);
    \draw[subarrow] (a_sum.south) -- (a_rec.north);
    \draw[subarrow] (a_rec.south) -- (a_madd.north);
    \draw[subarrow] (a_madd.south) -- (3.38, 1.46);

    \draw[fill=title_blue!2.5, draw=title_blue!72, semithick, rounded corners=4pt]
      (5.59, 0.88) rectangle (10.83, 8.32);
    \begin{scope}
      \clip[rounded corners=4pt] (5.59, 0.88) rectangle (10.83, 8.32);
      \fill[title_blue!12] (5.59, 7.76) rectangle (10.83, 8.32);
      \draw[title_blue!40, thin] (5.59, 7.76) -- (10.83, 7.76);
    \end{scope}
    \node[font=\sffamily\footnotesize\bfseries, text=title_blue!95!black]
      at (8.21, 8.04) {(b) Noise-conditioned processor};

    \node[tagbox, minimum width=2.40cm, minimum height=0.40cm, font=\sffamily\footnotesize\bfseries, text=title_blue!92!black]
      (b_mesh) at (8.40, 7.42) {Initial mesh \(\mathbf{M}\)};

    \draw[draw=title_blue!48, dashed, thin, rounded corners=3.5pt]
      (5.84, 2.38) rectangle (10.58, 7.02);

    \node[condbox, minimum width=3.20cm, minimum height=0.40cm, font=\sffamily\footnotesize\bfseries, text=cite_purple!90!black]
      (b_ln1) at (8.40, 6.46) {CLN};
    \node[plainbox, minimum width=3.20cm, minimum height=0.42cm, font=\sffamily\footnotesize\bfseries, text=title_blue!95!black]
      (b_attn) at (8.40, 5.72) {SSA};
    \node[addnode] (b_add1) at (8.40, 5.00) {+};

    \node[condbox, minimum width=3.20cm, minimum height=0.40cm, font=\sffamily\footnotesize\bfseries, text=cite_purple!90!black]
      (b_ln2) at (8.40, 4.20) {CLN};
    \node[plainbox, minimum width=3.20cm, minimum height=0.42cm, font=\sffamily\footnotesize\bfseries, text=title_blue!95!black]
      (b_ffn) at (8.40, 3.46) {FFN};
    \node[addnode] (b_add2) at (8.40, 2.74) {+};
    \node[font=\sffamily\footnotesize, text=black!58, anchor=east] at (10.37, 2.59) {(repeated)};

    \node[condbox, minimum width=3.20cm, minimum height=0.40cm, font=\sffamily\footnotesize\bfseries, text=cite_purple!90!black]
      (b_lnf) at (8.40, 1.94) {Final CLN};

    \node[outlbl] (b_out_mesh) at (8.40, 1.12) {Processed mesh \(\widetilde{\mathbf{M}}\)};

    \draw[subarrow] (b_mesh.south) -- (b_ln1.north);
    \draw[subarrow] (b_ln1.south) -- (b_attn.north);
    \draw[subarrow] (b_attn.south) -- (b_add1.north);
    \draw[subarrow] (b_add1.south) -- (b_ln2.north);
    \draw[subarrow] (b_ln2.south) -- (b_ffn.north);
    \draw[subarrow] (b_ffn.south) -- (b_add2.north);
    \draw[subarrow] (b_add2.south) -- (b_lnf.north);
    \draw[subarrow] (b_lnf.south) -- (8.40, 1.44);

    \fill[title_blue!82] (8.40, 6.86) circle (1.2pt);
    \draw[resarrow] (8.40, 6.86) -- (6.20, 6.86) -- (6.20, 5.00) -- (b_add1.west);
    \fill[title_blue!82] (8.40, 4.60) circle (1.2pt);
    \draw[resarrow] (8.40, 4.60) -- (6.20, 4.60) -- (6.20, 2.74) -- (b_add2.west);

    \draw[fill=title_blue!2.5, draw=title_blue!72, semithick, rounded corners=4pt]
      (11.18, 0.88) rectangle (16.42, 8.32);
    \begin{scope}
      \clip[rounded corners=4pt] (11.18, 0.88) rectangle (16.42, 8.32);
      \fill[title_blue!12] (11.18, 7.76) rectangle (16.42, 8.32);
      \draw[title_blue!40, thin] (11.18, 7.76) -- (16.42, 7.76);
    \end{scope}
    \node[font=\sffamily\footnotesize\bfseries, text=title_blue!95!black]
      at (13.80, 8.04) {(c) Mesh-to-grid decoder};

    \node[tagbox, minimum width=1.42cm, minimum height=0.66cm, font=\sffamily\footnotesize\bfseries, text=title_blue!92!black]
      (c_grid) at (12.04, 7.22) {Retained\\[0.5pt]grid \(\mathbf{G}\)};
    \node[condbox, minimum width=1.28cm, minimum height=0.66cm, font=\sffamily\footnotesize\bfseries, text=cite_purple!90!black]
      (c_eemb) at (13.64, 7.22) {Edge\\[0.5pt]embed};
    \node[tagbox, minimum width=1.68cm, minimum height=0.66cm, font=\sffamily\footnotesize\bfseries, text=title_blue!92!black]
      (c_mesh) at (15.38, 7.22) {Processed\\[0.5pt]mesh \(\widetilde{\mathbf{M}}\)};

    \node[condbox, minimum width=3.04cm, minimum height=0.48cm, font=\sffamily\footnotesize\bfseries, text=cite_purple!90!black]
      (c_msg) at (14.54, 6.02) {Message MLP \(\psi_e\)};

    \node[plainbox, minimum width=3.04cm, minimum height=0.46cm, font=\sffamily\footnotesize\bfseries, text=title_blue!95!black]
      (c_sum) at (14.54, 5.10) {Sum {\mdseries\textcolor{black!70}{(3 vertices)}}};

    \node[condbox, minimum width=3.04cm, minimum height=0.48cm, font=\sffamily\footnotesize\bfseries, text=cite_purple!90!black]
      (c_rec) at (14.54, 4.16) {Receiver MLP \(\psi_g\)};

    \node[addnode] (c_add) at (14.54, 3.24) {+};

    \node[plainbox, minimum width=3.04cm, minimum height=0.48cm, font=\sffamily\footnotesize\bfseries, text=title_blue!95!black]
      (c_out) at (14.54, 2.24) {Readout MLP};

    \node[outlbl] (c_out_f) at (14.54, 1.12) {Grid output \(\mathbf{R}\)};

    \draw[resarrow] (c_grid.south) -- (12.04, 3.24) -- (c_add.west);
    \fill[title_blue!82] (12.04, 6.02) circle (1.25pt);
    \draw[subarrow] (12.04, 6.02) -- (c_msg.west);
    \fill[title_blue!82] (12.04, 4.16) circle (1.25pt);
    \draw[subarrow] (12.04, 4.16) -- (c_rec.west);

    \draw[subarrow] (c_eemb.south) -- (c_eemb.south |- c_msg.north);
    \draw[subarrow] (c_mesh.south) -- (c_mesh.south |- c_msg.north);

    \draw[subarrow] (c_msg.south) -- (c_sum.north);
    \draw[subarrow] (c_sum.south) -- (c_rec.north);
    \draw[subarrow] (c_rec.south) -- (c_add.north);
    \draw[subarrow] (c_add.south) -- (c_out.north);
    \draw[subarrow] (c_out.south) -- (14.54, 1.44);

    \draw[fill=cite_purple!7, draw=cite_purple!65, semithick, rounded corners=2pt]
      (3.50, 0.22) rectangle (3.90, 0.50);
    \node[anchor=west, font=\sffamily\footnotesize, text=black!80]
      at (4.00, 0.36) {Conditioned via CLN (\(\mathbf{s}_\sigma\))};

    \draw[fill=white, draw=title_blue!78, semithick, rounded corners=2pt]
      (8.38, 0.22) rectangle (8.78, 0.50);
    \node[anchor=west, font=\sffamily\footnotesize, text=black!80]
      at (8.88, 0.36) {No direct noise conditioning};

  \end{tikzpicture}
  \captionsetup{justification=centering}
  \caption{\textbf{Shared encoder, processor, and decoder structure.} AlphaCast retains this GenCast-derived backbone (Sections~\ref{sec:encoder}--\ref{sec:decoder}). Colors distinguish direct noise conditioning. AlphaCast modifies the sparse self-attention (SSA) computation with a block-wise sparse layout and QK normalization (Section~\ref{sec:alphacast-attention}).}
  \label{fig:architecture-detail}
\end{figure}

GenCast uses the grid-to-mesh encoder and mesh-to-grid decoder design of GraphCast \citep{lam2023graphcast}, with a noise-conditioned Transformer as its mesh processor \citep{price2025gencast}. Figure~\ref{fig:architecture-detail} shows its shared structure; our changes to attention and model capacity are specified in Section~\ref{sec:alphacast}.

\paragraph{Denoiser structure.} At noise level \(\sigma>0\), the core network takes the scaled candidate and its conditioning inputs. Figure~\ref{fig:architecture-detail} shows how the encoder, processor, and decoder produce the raw output \(\mathbf{R}\):
\[
  (\mathbf{Z}/\sqrt{1+\sigma^2},\mathbf{X},\mathbf{C})
  \xrightarrow{\mathrm{Encoder}} (\mathbf{G},\mathbf{M})
  \xrightarrow{\mathrm{Processor}} (\mathbf{G},\widetilde{\mathbf{M}})
  \xrightarrow{\mathrm{Decoder}} \mathbf{R}.
\]
Here \(\mathbf{G}\) denotes the retained grid embeddings and \(\mathbf{M},\widetilde{\mathbf{M}}\) the initial and processed mesh embeddings. Following the preconditioning of \citet{karras2022edm} with \(\sigma_{\mathrm{data}}=1\), the denoiser estimates the clean target by combining the raw decoder output \(\mathbf{R}\) with a skip connection from the \emph{unscaled} candidate:
\[
  D_\theta(\mathbf{Z},\sigma;\mathbf{X},\mathbf{C})
  = \frac{1}{1+\sigma^2}\mathbf{Z}
  + \frac{\sigma}{\sqrt{1+\sigma^2}}\mathbf{R}.
\]

\paragraph{Feature dimensions.} Let \(c_X\), \(c_C\), and \(c_Y\) denote the packed weather-input, conditioning, and target widths. Grid and mesh embeddings have width \(d\). The reference processor uses \(d=512\); the version-specific widths in our implementation are given in Appendix~\ref{app:features}.

\subsubsection{Grid-to-mesh encoder}\label{sec:encoder}
The encoder embeds grid points and mesh vertices, then transfers information from the grid to the mesh in one message-passing step. The latitude--longitude grid includes both poles and runs from \(0^\circ\) east up to, but not including, \(360^\circ\) east, with uniform angular spacing on both axes. The mesh starts from an icosahedron inscribed in the unit sphere. Each refinement splits every triangular face into four at its edge midpoints and projects the new vertices onto the sphere. The \(1.0^\circ\) model uses five refinements (10,242 vertices), and the \(0.25^\circ\) model uses six (40,962 vertices). A grid point sends a message to each mesh vertex whose chord distance from it is at most 0.6 times the longest edge in the refined icosahedral mesh.

\paragraph{Geometric features.} Each node at latitude \(\varphi\) and longitude \(\lambda\) carries the three geometric channels \(\mathbf{f}^{\mathrm{geom}}=(\sin\varphi,\cos\lambda,\sin\lambda)\). For a directed edge \(s\to r\), let \(\boldsymbol\Delta_{sr}=\mathbf{p}_s-\mathbf{p}_r\) be the sender-minus-receiver displacement on the unit sphere. Its outward, eastward, and northward components \((\Delta_R,\Delta_E,\Delta_N)\) in the receiver's local frame are given by the active right-handed rotation \(R_y(\varphi_r)R_z(-\lambda_r)\boldsymbol\Delta_{sr}\). The four edge features are scaled together as follows:
\begin{equation}
  \frac{1}{L_E}\bigl(\lVert\boldsymbol\Delta_{sr}\rVert_2,\Delta_R,\Delta_E,\Delta_N\bigr),
  \qquad L_E=\max_{(s,r)\in E}\lVert\boldsymbol\Delta_{sr}\rVert_2,
  \label{eq:edge-geometry}
\end{equation}
Here \(E\) is the transfer's directed edge set, so the encoder and decoder use separate normalizers.

\paragraph{Input features.} For grid row \(i\) and mesh vertex \(j\), the raw node inputs to their respective embedders are
\[
  [\mathbf{Z}_i/\sqrt{1+\sigma^2},\,\mathbf{X}_i,\,\mathbf{C}_i,\,\mathbf{f}^{\mathrm{geom}}_i],
  \qquad [\mathbf{0}_{c_Y+c_X+c_C},\,\mathbf{f}^{\mathrm{geom}}_j],
\]
Brackets denote channel concatenation. The padding introduced by our attention implementation is described in Appendix~\ref{app:attention}.

\paragraph{MLPs and noise conditioning.} The three embedders and three update MLPs have separate parameters. Each uses two biased linear layers (\(n_{\mathrm{in}}\to d\to d\)) with SiLU between them, followed by noise-conditioned layer normalization (CLN). Given an activation \(\mathbf{h}\) and noise embedding \(\mathbf{s}_\sigma\), each CLN site computes:
\[
  \operatorname{CLN}(\mathbf{h};\mathbf{s}_\sigma)=(1+\mathbf{a})\odot\operatorname{LN}(\mathbf{h})+\mathbf{b},
  \qquad [\mathbf{a},\mathbf{b}]=\mathbf{W}\mathbf{s}_\sigma+\mathbf{b}_0,
  \quad \mathbf{a},\mathbf{b}\in\mathbb{R}^d,
\]
using site-specific parameters \((\mathbf{W},\mathbf{b}_0)\), where \(\operatorname{LN}\) normalizes across channels with \(\epsilon=10^{-5}\) and no learned affine parameters. To obtain the noise embedding \(\mathbf{s}_\sigma\in\mathbb{R}^{16}\), concatenate the 32 cosines followed by the 32 sines of \(2\pi\ell\log(\sigma)/16\) (\(\ell=1,\ldots,32\)) and pass the resulting vector through a biased \(64\to32\to16\) MLP with intermediate GELU; this per-sample embedding is shared across all nodes, edges, and modules.

\paragraph{Message passing.} Embed grid, mesh, and edge features as \(\mathbf{g}_i,\mathbf{m}_j,\mathbf{e}_{ij}\) with separate MLPs, then compute:
\begin{align}
  \mathbf{u}_{ij} &= \gamma_{\mathrm{G2M}}\,\phi_e([\mathbf{m}_j,\mathbf{g}_i,\mathbf{e}_{ij}];\mathbf{s}_\sigma), \notag\\
  \mathbf{M}_j &= \mathbf{m}_j + \phi_m\!\left([\mathbf{m}_j,\textstyle\sum_{i\to j}\mathbf{u}_{ij}];\mathbf{s}_\sigma\right), \label{eq:encoder-message}\\
  \mathbf{G}_i &= \mathbf{g}_i + \phi_g(\mathbf{g}_i;\mathbf{s}_\sigma), \notag
\end{align}
where \(\gamma_{\mathrm{G2M}}\) denotes an aggregation scale. Our resolution-dependent values are specified in Appendix~\ref{app:features}.

\subsubsection{Noise-conditioned processor}\label{sec:processor}
The processor retains the grid embeddings \(\mathbf{G}\) for the decoder and updates the mesh embeddings with 16 Transformer blocks of width 512, each with four attention heads of width 128. Each block applies self-attention to a noise-conditioned, normalized input and adds the result to that input. A second residual branch applies a pointwise feed-forward network, with widths \(512\to2048\to512\) and intermediate GELU, after a separate conditional normalization. A final conditional normalization follows the last block.

In the reference attention pattern, each mesh vertex attends to itself and vertices within 32 mesh edges. If \(A^{\mathrm{ref}}_{ij}\) is the indicator for that neighborhood, the per-head computation uses projected queries, keys, and values:
\[
  L^{\mathrm{ref}}_{ij}=
  \begin{cases}
    \mathbf{q}_i^\top\mathbf{k}_j/\sqrt{d_h}, & A^{\mathrm{ref}}_{ij}=1,\\
    -\infty, & A^{\mathrm{ref}}_{ij}=0,
  \end{cases}
  \qquad
  \mathbf{o}_i=\sum_j\operatorname{softmax}(\mathbf{L}^{\mathrm{ref}}_{i,:})_j\,\mathbf{v}_j.
\]
Our block-wise sparse attention layout and additional query--key normalization modify this computation (Appendix~\ref{app:attention}). They are distinct from the noise-conditioned layer normalization used throughout the inherited backbone.

\subsubsection{Mesh-to-grid decoder}\label{sec:decoder}
The decoder combines retained grid embeddings \(\mathbf{G}\) with processed mesh embeddings \(\widetilde{\mathbf{M}}\) to produce \(\mathbf{R}\). For each grid point \(i\), the three vertices \(\mathcal{T}_i\) of the nearest mesh triangle send messages to \(i\). Distance is measured to the triangle itself.

The edge embedder (\(4\to d\to d\)) and both update MLPs---\(\psi_e\) (\(3d\to d\to d\)) and \(\psi_g\) (\(2d\to d\to d\))---use the encoder's MLP structure with separate parameters. Let \(\mathbf{e}^{\mathrm{M2G}}_{ji}\) be the embedding of the features from Eq.~\eqref{eq:edge-geometry}. The decoder sums the three incoming messages, then updates the grid embedding:
\begin{align*}
  \mathbf{u}^{\mathrm{M2G}}_{ji}
    &= \psi_e([\mathbf{G}_i,\widetilde{\mathbf{M}}_j,\mathbf{e}^{\mathrm{M2G}}_{ji}];\mathbf{s}_\sigma),\\
  \mathbf{G}'_i
    &= \mathbf{G}_i+\psi_g\!\left([\mathbf{G}_i,\textstyle\sum_{j\in\mathcal{T}_i}\mathbf{u}^{\mathrm{M2G}}_{ji}];\mathbf{s}_\sigma\right).
\end{align*}
A pointwise readout maps \(\mathbf{G}'_i\) to \(\mathbf{R}_i\) using two biased linear layers of widths \(d\to d\to c_Y\) with SiLU between them. The readout has no output activation, normalization, or direct noise conditioning.

\subsection{Noise Distribution and Denoising Objective}\label{app:noise-objective} Draw one noise level per example, with \(\sigma^{1/7}\) uniform between \(0.02^{1/7}\) and \(88^{1/7}\), as in the GenCast training recipe \citep{price2025gencast}. Scale spherical Gaussian noise \(\boldsymbol\epsilon\) by the same \(\sigma\) at all channels and lead times, then estimate the clean target in one denoiser call:
\[
  \mathbf{Z}=\mathbf{Y}+\sigma\boldsymbol\epsilon,
  \qquad \widehat{\mathbf{Y}}=D_\theta(\mathbf{Z},\sigma;\mathbf{X},\mathbf{C}).
\]
Draw an independent spherical noise field for each example, channel, and lead time in both training and sampling. Let \(L\) be the number of latitude rows minus one. In a real spherical harmonic basis orthonormal under surface area on the unit sphere, use degrees \(\ell=0,\ldots,L-1\). Draw independent zero-mean Gaussian coefficients with variance \(4\pi/[L(2\ell+1)]\) for every mode of degree \(\ell\), then evaluate the expansion on the latitude--longitude grid. The noise variance is one at every location, and each degree contributes the same total power in expectation.

We weight each squared error by the noise level, the area represented by its grid point, and its target channel:
\[
  \mathcal{L}(\theta)=\mathbb{E}\!\left[
    \frac{1+\sigma^2}{\sigma^2}\,\frac{1}{N_g}
    \sum_{i=1}^{N_g} a_i\sum_{c=1}^{c_Y}w_c
      (\widehat{Y}_{ic}-Y_{ic})^2
  \right].
\]
The EDM noise weight uses \(\sigma_{\mathrm{data}}=1\) \citep{karras2022edm}. We adopt area weighting from GraphCast \citep{lam2023graphcast} and compute \(a_i\) as the absolute cosine of latitude rescaled to mean one.

\paragraph{Default channel weights.} The reference weighting assigns each atmospheric variable weights proportional to pressure and normalized across its levels. The single-level weight is 1 for 2-m temperature and 0.1 for the other targets. AlphaCast-v0 retains this rule. The synoptic weighting used for AlphaCast-v1 is a subsequent fine-tuning change (Appendix~\ref{sec:pre-training-variables}).

\FloatBarrier
\section{AlphaCast Implementation and Training Details}\label{app:alphacast-details}

\subsection{Feature Packing and Preprocessing}\label{app:features}
\paragraph{Tensor shapes.} Each grid point has \(c_X\) input-state channels, \(c_C\) conditioning channels, and \(c_Y\) target channels. The widths \((c_X,c_C,c_Y)\) are \((166,14,84)\) for AlphaCast-v0 and \((258,25,174)\) for AlphaCast-v1. Grid and mesh embeddings use the processor width. Both models use head width 128 and feed-forward width 2048.

\paragraph{Conditioning fields.} We include the static fields once per forecast call. At each input and forecast time, add the sine and cosine of two phases to \(\mathbf{C}_t\). The annual phase in cycles is the one-based UTC day of year divided by 365; the local daily phase is the UTC hour divided by 24 plus east longitude divided by \(360^\circ\).

\paragraph{Normalization and missing values.} Standardize weather inputs, static fields, and clock features by channel. For sea-surface temperature (SST), replace missing input and target values with the minimum in the normalization statistics before standardizing inputs or forming training residuals. After packing the standardized inputs and normalized targets, replace any remaining missing entries with zero.

\paragraph{Grid-to-mesh scaling.} In Eq.~\eqref{eq:encoder-message}, we use \(\gamma_{\mathrm{G2M}}=1\) at \(1.0^\circ\) and \(1/4\) at \(0.25^\circ\) for both versions, with no further normalization by the number of incoming edges or by a fixed divisor.

\subsection{Block-Wise Sparse Attention Implementation}\label{app:attention}
We implement block-wise sparse attention using PyTorch FlexAttention \citep{dong2025flexattention}. The processor applies sparse attention to blocks of mesh slots.

\paragraph{Multi-head attention and QK normalization.} The binary mask \(\mathbf{A}\) is shared across all examples, heads, and Transformer blocks, with \(\mathbf{A}_{ij}=1\) permitting query slot \(i\) to attend to key slot \(j\). Bias-free linear projections produce query, key, and value vectors of width \(d\). Split each vector into \(n_h\) heads of width \(d_h\). Apply parameter-free RMS normalization to each head's queries and keys, but not its values:
\[
  \widehat{\mathbf{x}}=\frac{\mathbf{x}}{\sqrt{\lVert\mathbf{x}\rVert_2^2/d_h+\epsilon_{\mathrm{rms}}}},
\]
where \(\epsilon_{\mathrm{rms}}\) is a stabilizer (\(2^{-23}\) in single precision). Each head computes masked logits and a weighted sum:
\[
  \mathbf{L}_{ij} =
  \begin{cases}
    \widehat{\mathbf{q}}_i^\top\widehat{\mathbf{k}}_j/\sqrt{d_h}, & \mathbf{A}_{ij}=1,\\
    -\infty, & \mathbf{A}_{ij}=0,
  \end{cases}
  \qquad
  \mathbf{o}_i=\sum_j\operatorname{softmax}(\mathbf{L}_{i,:})_j\,\mathbf{v}_j,
\]
A biased \(d\to d\) projection combines the concatenated head outputs.

\paragraph{Block-wise sparse layout and mask.} Pack the \(N_m\) mesh vertices into blocks of \(B=64\) slots. The reference graph contains all ordered vertex pairs within 32 mesh edges, including self-pairs.
\begin{enumerate}
  \item \emph{Clustering.} Order vertices by reverse Cuthill--McKee \citep{liu1976reverse}. Cluster their unit-sphere coordinates into \(n_c=\lceil N_m/B\rceil\) groups using Euclidean K-means.
  \item \emph{Packing.} Compute a 3D Morton code from the quantized mesh coordinates \citep{morton1966sequencing}. Sort vertices within each cluster by Morton code and split them into blocks of at most \(B\) vertices. Sort the blocks by the Morton codes of their mean coordinates and pad them to \(B\) slots.
  \item \emph{Selection and mask.} Generate candidate layouts using multiple K-means initializations and select the best layout using a packing score computed from the reference graph. Activate a query--key block pair if it contains at least one vertex pair in the 32-hop reference graph. Attention allows all slot pairs within an active block pair, including padding slots and vertex pairs beyond 32 hops.
\end{enumerate}

\paragraph{Padded mesh slots.} Padding slots start with zero raw features and have no grid--mesh transfer edges. They pass through the encoder MLPs and all processor updates, including attention. The decoder uses only real mesh vertices.

\subsection{Target Scaling and Autoregressive Rollout}\label{app:targets-rollout}
Let \(t\) be the latest input time, measured in hours. Write \(\mathbf{X}_s\) for the normalized weather state at time \(s\), \(\mathbf{C}_t\) for the encoded static and time-dependent conditioning features, and \(\mathbf{Y}_{t+h}\) for the normalized forecast target at lead time \(h\). For variables also present in the inputs, the target is the physical-unit change from the latest state at \(t\), divided by the standard deviation of that change without subtracting a residual mean. If a single-level variable has no 6-h difference statistics, use its 12-h residual scale. The models learn these conditional distributions:
\[
\begin{alignedat}{2}
  \text{(AlphaCast-v0)}\quad &p\bigl(\phantom{\mathbf{Y}_{t+6},\,}\mathbf{Y}_{t+12}
  &\;\bigm|\;&\mathbf{X}_{t-12},\,\phantom{\mathbf{X}_{t-6},\,}\mathbf{X}_t,\,\mathbf{C}_t\bigr),\\
  \text{(AlphaCast-v1)}\quad &p\bigl(\mathbf{Y}_{t+6},\,\mathbf{Y}_{t+12}
  &\;\bigm|\;&\mathbf{X}_{t-12},\,\mathbf{X}_{t-6},\,\mathbf{X}_t,\,\mathbf{C}_t\bigr).
\end{alignedat}
\]

\paragraph{Weather variables.} Input states include six atmospheric variables at 13 pressure levels and the single-level variables in Table~\ref{tab:weather-variables}. Both models predict every input variable at each lead time, along with precipitation accumulated over the 12 hours ending at each valid time, so the two AlphaCast-v1 accumulation periods overlap. Divide by the raw precipitation standard deviation unless the 6-h difference statistics supply a separate scale for the 6-h lead time.

\paragraph{Autoregressive rollout.} Recover the physical change at each lead time by multiplying the sampled residual by its scale, then add the latest input state in physical units. Precipitation is rescaled without adding a baseline and is not fed back. Reset predicted SST to the fill value where SST was missing in the final frame of the initial window. Standardize the recovered states and recompute the time features for the next forecast call.

Each call advances the window by 12~h. Start each ensemble member from the same initial conditions, with independent noise for every member and call.

\subsection{ERA5 Training Protocol}\label{app:era5-training}
Following the reference resolution schedule, both AlphaCast models train at \(1.0^\circ\) and then fine-tune at \(0.25^\circ\) using the six-hourly, \(1440\times721\) WeatherBench~2 product \citep{rasp2024weatherbench2} of ERA5 \citep{hersbach2020era5}. It supplies the 12-h precipitation field; for AlphaCast-v1, we take 2-m dewpoint from the hourly product at matching times. Both stages of the main comparison train on 1979--2018 and use 2019 for both validation and global evaluation, without a separate test year. Enumerate the forecast windows of Section~\ref{sec:forecast-formulation} at 6-h intervals within each split. Both stages use precomputed normalization statistics.

\subsubsection{Training at \texorpdfstring{\(1.0^\circ\)}{1.0 degrees}}\label{sec:pre-training-era5}
Retain every fourth grid point along each axis of the \(0.25^\circ\) WeatherBench~2 grid to form the coarse grid. Both coarse runs were configured to use the base loss weights.

Both models train for 1,000 epochs with a batch size of 32 and bfloat16 mixed precision. The coarse trainer uses AdamW with \(\beta_1=0.9\), \(\beta_2=0.95\), \(\epsilon=10^{-8}\), and weight decay of 0.1. The learning rate warms up linearly to \(10^{-3}\) over 1,000 optimizer updates, then decays on a cosine schedule.

\subsubsection{Fine-tuning at \texorpdfstring{\(0.25^\circ\)}{0.25 degrees}}\label{sec:pre-training-variables}
We initialize from each model's \(1.0^\circ\) weights and fine-tune at \(0.25^\circ\) for 40 epochs with a fresh optimizer and a nominal batch size of 32. We use the AlphaCast-v0 coarse AdamW settings, bfloat16 mixed precision, and no gradient clipping. The learning rate warms up linearly to \(10^{-4}\) over 5,000 optimizer updates, then decays on a cosine schedule.

AlphaCast-v0 retains the base channel weights. For the AlphaCast-v1 model evaluated in the main comparison, synoptic fine-tuning triples the weights of geopotential at 700, 500, 300, 250, and 200~hPa, both horizontal wind components at 500, 300, 250, and 200~hPa, temperature at 700, 500, and 300~hPa, and mean sea-level pressure. We use the same channel weights at both lead times.

\begin{table}[htbp]
  \centering
  \caption{\textbf{Training compute for AlphaCast-v1.}
  Wall-clock time and aggregate GPU-hours for one training sequence. Both stages use eight NVIDIA H200 GPUs.}
  \label{tab:alphacast-training-compute}
  \small
  \begin{tabular*}{\linewidth}{@{\extracolsep{\fill}}lrrr@{}}
    \toprule
    Training stage & Epochs & Wall-clock time & GPU-hours (approx.) \\
    \midrule
    \(1.0^\circ\) pretraining & 1,000 & 447.7 h (18.7 days) & 3,580 \\
    \(0.25^\circ\) fine-tuning & 40 & 227.1 h (9.5 days) & 1,820 \\
    \midrule
    Combined stages & --- & 674.8 h (28.1 days) & 5,400 \\
    \bottomrule
  \end{tabular*}
\end{table}

\paragraph{Extended-data fine-tuning for operational use.} We fine-tune both operational variants at \(0.25^\circ\) on an extended ERA5 record covering 1 January 1979 through 31 December 2022 and 15 January 2024 through 14 January 2026. Calendar year 2023 is excluded from training and used for retrospective evaluation.

\subsection{Development Comparison Protocol}\label{app:ablation-protocol}
Each development configuration follows the main ERA5 training schedule. For each comparison of synoptic and base weighting, both fine-tunes start from the same coarse checkpoint.

\FloatBarrier
\section{KIM and Regional Adaptation Details}\label{app:adaptation-details}

\subsection{AlphaCast-KIM: Data and Global Fine-Tuning}\label{app:kim-details}
\paragraph{Data and temporal split.} We use six-hourly NIMS/KMA GDAPS-KIM analyses. For the global dataset, we bilinearly interpolate the \(0.125^\circ\) analyses to a \(0.25^\circ\) grid, wrapping longitude and using the nearest source latitude at each pole. Training uses [1 May 2020, 1 January 2023) and [15 January 2024, 14 May 2025). Validation uses [1 January 2023, 15 January 2024) and includes the 24 starts evaluated in 2023. Each 24-h input--target window lies within a single interval.

\paragraph{Atmospheric variable conversion.} The six atmospheric variables use the same 13 pressure levels as the ERA5 task. Geopotential height is multiplied by \(9.80665~\mathrm{m\,s^{-2}}\) to obtain geopotential; temperature and Earth-relative horizontal winds are taken directly. Pressure velocity is derived from geometric vertical velocity \(w_z\) as
\[
  \omega=-\rho g w_z,\qquad
  \rho=\frac{p}{287\,T(1+0.61q_{\mathrm{aux}})}.
\]
Here \(q_{\mathrm{aux}}\) is derived from the KIM humidity field \(r\), in percent, as
\[
  e_{\mathrm{aux}}=\frac{r}{100}e_{\mathrm{sat,mix}}(T),\qquad
  q_{\mathrm{aux}}=\frac{\epsilon e_{\mathrm{aux}}}{p-(1-\epsilon)e_{\mathrm{aux}}},
\]
where \(\epsilon=R_d/R_v\) and \(e_{\mathrm{sat,mix}}\) is the mixed-phase saturation vapor pressure implemented in Earthkit-meteo 0.6.2 \citep{earthkitmeteo062}.

We compute the specific-humidity target from relative humidity over water, \(RH_w\), and temperature \(T_c\) in degrees Celsius:
\[
  e=\frac{RH_w}{100}\,611.2
     \exp\!\left(\frac{17.67T_c}{T_c+243.5}\right),
  \qquad q=\frac{0.622e}{p-0.378e},
\]
with \(e\) and \(p\) in Pa. Before 24 June 2020 at 18 UTC, \(RH_w\) is reconstructed from the available relative humidity using the water/ice saturation conversion. The 50--150~hPa range is less reliable because small humidity values are sensitive to GRIB rounding.

\paragraph{Surface and static fields.} We compute KIM total column water by trapezoidally integrating specific humidity from 1000 to 300~hPa, including levels below terrain, and dividing by \(9.81\,\mathrm{m\,s^{-2}}\) with pressure in pascals. ERA5 total column water covers the full atmospheric column and includes condensed water. SST land-fill values are converted to missing values and then handled by the model's SST fill rule; KIM updates SST at 06 UTC once per day. Surface geopotential and the land--sea mask come from KIM, while the three subgrid orographic descriptors come from ERA5.

\paragraph{Precipitation targets.} The KIM analyses provide 3-h precipitation. We pair the KIM atmospheric states with ERA5 6- and 12-h precipitation totals as training targets.

\paragraph{Channel adaptation and normalization.} Both precipitation channels are target-only. We initialize from ERA5 AlphaCast-v1, copying the 12-h precipitation decoder weights to the new 6-h target and zero-initializing the added input weights.

We use ERA5 normalization statistics. At both forecast leads, we divide the 6-h precipitation accumulation by its standard deviation \(1.980 \times 10^{-3}\,\mathrm{m}\), estimated from 1979--2019 ERA5 data.

\paragraph{Global fine-tuning.} We fine-tune the main ERA5 AlphaCast-v1 model for 100 epochs with a nominal batch size of 32 examples per optimizer update. AdamW uses learning rate \(10^{-4}\), weight decay 0.1, and \((\beta_1,\beta_2)=(0.9,0.95)\), with 2,000 warmup updates followed by cosine decay and bfloat16 mixed precision. It uses the synoptic loss weighting and gives the new 6-h precipitation target weight 0.1.

\subsection{AlphaCast-KIM-Regional: Network and Fine-Tuning}\label{app:regional-details}
AlphaCast-KIM-Regional jointly forecasts on a \(0.25^\circ\) global grid and a \(0.125^\circ\) regional grid. Both use the KIM variables and time split in Appendix~\ref{app:kim-details}.

\paragraph{Regional grid and mesh.} The regional dataset crops the provided KIM analysis grid without interpolation, giving \(405\times809\) points over approximately \(9.69^\circ\)--\(60.19^\circ\)N and \(69.5^\circ\)--\(170.5^\circ\)E. The global branch uses the six-times-refined mesh with 40,962 vertices. The regional branch uses an eight-times-refined mesh cropped to its transfer-connected vertices and a \(2^\circ\) halo around the regional data box, giving 71,419 vertices.

ERA5 precipitation and the three ERA5 orographic descriptors are bilinearly interpolated from \(0.25^\circ\) to the regional grid.

\paragraph{Joint network.} Separate global and regional encoders map their grids to their respective mesh embeddings. We concatenate the embeddings, process them with a shared AlphaCast-v1 Transformer, and split the outputs for separate decoders. Learned grid-type and mesh-type embeddings distinguish the two branches.

Both encoders and decoders are initialized from the adapted global AlphaCast-v1 weights. We copy the processor and noise embedding and initialize the type embeddings to zero.

\paragraph{Cross-scale graph.} We build a 32-hop graph within each submesh and add directed edges from up to 64 global vertices to each regional vertex. We select the nearest vertices within a chord radius of eight times the longest global mesh edge. This graph determines the active attention blocks (Appendix~\ref{app:attention}). An active block can connect additional vertex pairs beyond the explicit graph edges.

\paragraph{Joint diffusion objective.} Each paired training example uses synchronized global and regional windows. A common noise level \(\sigma\) is sampled for both domains. Global targets use the spherical noise distribution of Appendix~\ref{app:noise-objective}, while regional targets use independent Gaussian noise at each grid location. Both domains jointly predict the 6- and 12-h targets, and the training loss is
\[
  \mathcal{L}_{\mathrm{joint}}
  =\sum_{d\in\{\mathrm{global},\mathrm{regional}\}}
    \sum_{h\in\{6,12\}}\mathcal{L}_{d,h}.
\]
The regional model weights the two domains and two lead times equally and uses the base variable weights. At inference, both branches follow the sampling schedule in Appendix~\ref{app:sampling}; initialization and churn use spherical Gaussian noise on the global grid and independent standard Gaussian noise on the regional grid.

\paragraph{Training configuration.} We train for 100 epochs (18,300 updates) with the same optimizer, schedule, batch size, and precision as in global KIM fine-tuning. We evaluate the regional branch of the final model.

\begin{figure}[!htbp]
  \centering
  \includegraphics[width=\linewidth]{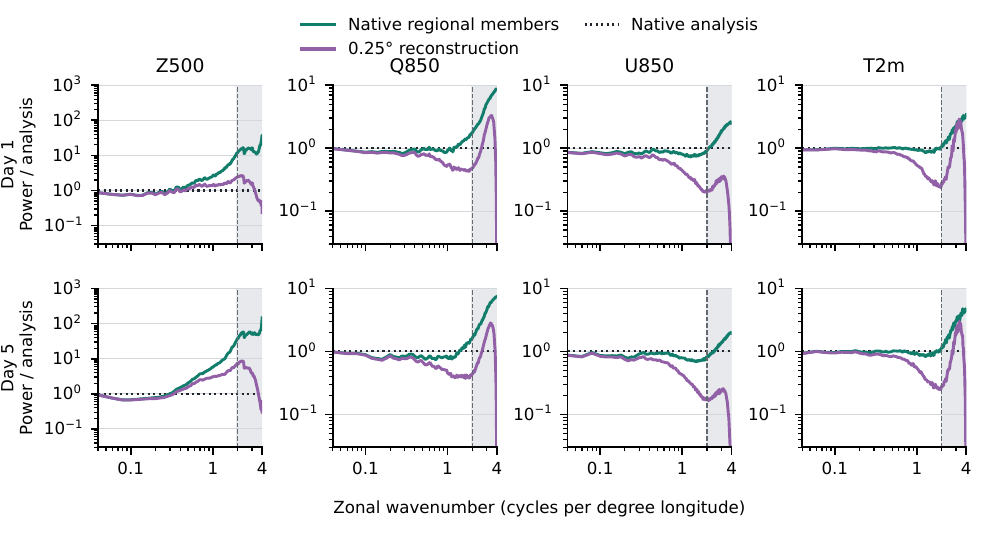}
  \caption{\textbf{Zonal spectral power relative to native KIM analyses at days~1 and~5.} Spectra are averaged over 50 members and 24 starts with cosine-latitude weighting over \(20^\circ\)--\(55^\circ\)N, \(100^\circ\)--\(150^\circ\)E. The control reconstructs the regional forecasts from a \(0.25^\circ\) grid. Shading marks wavelengths of \(0.25^\circ\)--\(0.5^\circ\). Vertical scales differ between variables.}
  \label{fig:regional-structure}
\end{figure}

\paragraph{Verification of fine-grid structure.}\label{app:regional-structure}
We compare 50-member regional forecasts with native KIM analyses at days~1 and~5 over \(20^\circ\)--\(55^\circ\)N, \(100^\circ\)--\(150^\circ\)E on 24 starts. The control bilinearly resamples each forecast to \(0.25^\circ\) and back without antialiasing. Figure~\ref{fig:regional-structure} shows forecast-to-analysis power ratios from linearly detrended, Hann-windowed zonal spectra, averaged over starts, members, and latitude with cosine-latitude weights.

At wavelengths of \(0.25^\circ\)--\(0.5^\circ\), U850 and T2m have lower ensemble-mean error power than both the zero-amplitude and reconstruction baselines at both leads. Error reductions relative to reconstruction range from 30\% to 68\%, and paired 95\% bootstrap intervals over starts support improvements against both baselines. The gains persist with a Tukey window. Q850 improves on the reconstruction, while its skill against zero amplitude is inconclusive. Z500 has excess spectral power and higher error than either baseline. This band contains less than 0.1\% of the analysis's nonzero zonal variance.

\end{document}